%% file: main.tex
\pdfoutput=1
\documentclass[11pt]{article}

\PassOptionsToPackage{table}{xcolor}

\usepackage[preprint]{acl}

\usepackage{times}
\usepackage{latexsym}
\usepackage[T1]{fontenc}
\usepackage[utf8]{inputenc}
\usepackage{microtype}
\usepackage{inconsolata}

\usepackage{graphicx}
\usepackage{subcaption}
\usepackage{booktabs}
\usepackage{multirow}
\usepackage{array}
\usepackage{amsmath}
\usepackage{amssymb}
\usepackage{mathtools}
\usepackage{amsthm}
\usepackage{algorithm}
\usepackage{algorithmic}

\usepackage[capitalize,noabbrev]{cleveref}

\theoremstyle{plain}

\theoremstyle{definition}

\theoremstyle{remark}

\definecolor{bestbg}{HTML}{DCFCE7}
\definecolor{secondbg}{HTML}{FEF9C3}
\newcommand{\best}[1]{\cellcolor{bestbg}\textbf{#1}}
\newcommand{\bestplain}[1]{\cellcolor{bestbg}\textbf{#1}}
\newcommand{\second}[1]{\cellcolor{secondbg}#1}

\newcommand{\fleet}{\texorpdfstring{\textsc{FLEET}}{FLEET}}
\newcommand{\fleetcore}{\texorpdfstring{\textsc{FLEET-Core}}{FLEET-Core}}
\newcommand{\fleetrules}{\texorpdfstring{\textsc{FLEET-Rules}}{FLEET-Rules}}
\newcommand{\fleetroute}{\texorpdfstring{\textsc{FLEET-Route}}{FLEET-Route}}

\title{What Should LLM Agents Learn from Their Peers?\\
  Selective Experience Transfer with \fleet{}}

\author{%
  Ruiyi Yang\textsuperscript{1,2},\enspace Du Yin\textsuperscript{1,2},\enspace Zechen Li\textsuperscript{1},\enspace Lihuan Li\textsuperscript{1,2},\enspace Baiyu Chen\textsuperscript{1},\\
  \textbf{Jiru Wang\textsuperscript{1},\enspace Imran Razzak\textsuperscript{4,1},\enspace Hao Xue\textsuperscript{3,2,1},\enspace Flora D Salim\textsuperscript{1,2}}\\[3pt]
  \normalfont \textsuperscript{1}University of New South Wales\quad \textsuperscript{2}DataCruiser\\
  \normalfont \textsuperscript{3}The Hong Kong University of Science and Technology (Guangzhou)\\
  \normalfont \textsuperscript{4}Mohamed Bin Zayed University of Artificial Intelligence\\
  \normalfont \texttt{ruiyi.yang@unsw.edu.au}%
}

\hypersetup{
  pdftitle={What Should LLM Agents Learn from Their Peers? Selective Experience Transfer with FLEET},
  pdfauthor={Ruiyi Yang, Du Yin, Zechen Li, Lihuan Li, Baiyu Chen, Jiru Wang, Imran Razzak, Hao Xue, Flora D Salim}
}

\begin{document}
\maketitle

\begin{abstract}
  \input{sections/00_abstract}
\end{abstract}

\input{sections/01_introduction}
\input{sections/02_related_work}
\input{sections/03_method}
\input{sections/04_experiments}
\input{sections/05_analysis}
\input{sections/06_conclusion}

\section*{Limitations}
\label{sec:limitations}
Our evaluation uses three frozen models and fixed practice pools. We test two policies each in Airline and Retail. A policy revision may change which steps need masking in stored examples.

\section*{Ethical Considerations}
Our experiments use simulated interactions and involve no human participants. We assume that peers have permission to share their records. Later turns can reveal a masked decision or repeat personal information. Systems that share traces should restrict access, remove sensitive data, and check consequential actions against the recipient's current policy before execution.

\paragraph{Use of AI assistants.}
We used AI assistants for coding, experiment orchestration, figure preparation, and editing the manuscript. The authors take responsibility for the contents of the paper.

\bibliography{references}

\clearpage
\appendix
\input{sections/appendix}

\end{document}

%% file: sections/00_abstract.tex
When policies conflict, agents can perform worse with successful peer demonstrations than with no memory.
A peer can show an agent what to check and then take an action the agent's policy forbids.
We present \fleet{}, a training-free method that selects which steps to share and when a failure warrants a rule.
In successful traces, \fleet{} masks each action it flags as policy-dependent along with the immediate result that could reveal the decision.
For failures, \fleet{} asks the model to write a conditional rule only when the trace, a successful retry, or a test report indicates what to change.
Across three frozen models, combining examples and rules yields higher mean scores than either alone in 10 of 11 procedural transfer settings.
\fleet{} outscores Memp on average across six Qwen settings at nearly the same input cost.
With examples fixed, reports raise Qwen's completion rate by 11 percentage points on AppWorld scenarios no peer solved in practice.
We score each Airline and Retail outcome under both policies to identify errors that would count as successes for the peer.
On Airline tasks where policies disagree, Qwen makes 63 such errors in 112 trials with unedited demonstrations and 16 with \fleet{}.

%% file: sections/01_introduction.tex
\section{Introduction}
\label{sec:intro}

\begin{figure*}[t]
  \centering
  \includegraphics[width=\textwidth]{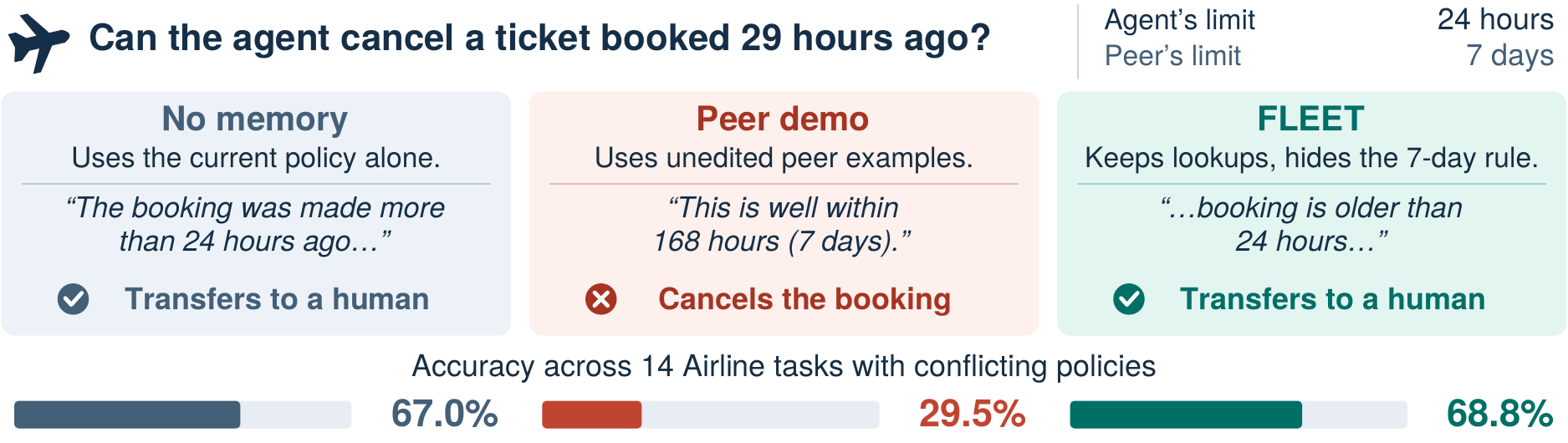}
  \caption{Qwen on Airline (task \texttt{1@11}, seed 40). \fleet{} filters the same two peer examples and adds conditional rules. Bars cover both policy directions and four user seeds (112 trials per method).}
  \label{fig:core_discoveries}
\end{figure*}

A customer asks an airline agent to cancel a ticket booked 29 hours ago. The cancellation window is 24 hours. Without memory, the agent checks the booking time and refers the customer to a human. After seeing two successful demonstrations from peers with a seven-day window, the same model cancels the ticket (\cref{fig:core_discoveries}). Both policies require the same lookup. Only one permits cancellation.

On AppWorld, an agent places the requested order, submits a confirmation, and fails the task. The failure flag alone cannot tell a peer whether to change the checkout procedure or the reply. A test report reveals that the task required an empty answer.

Agents can retrieve demonstrations~\citep{zheng2024synapse,kagaya2024rap}, extract strategies from successes and failures~\citep{ouyang2026reasoningbank}, or combine examples with advice~\citep{zhao2024expel}. Whatever form the memory takes, the recipient may need to change one step in a successful trace and keep most of a failed one.

\emph{How can an agent tell which steps in a peer's trajectory to keep or change?}

We present \fleet{}, a training-free method for sharing masked examples and conditional rules (\cref{fig:framework}). The airline agent sees the booking lookup and applies its own deadline. A rule from the test report tells the shopping agent to leave the answer empty for action-only requests.

We make three contributions.
\begin{itemize}
  \item \textbf{Decision masking.} \fleet{} masks each action it flags as policy-dependent along with its immediate result. On Airline tasks where policies disagree, the mask alone raises Qwen's accuracy by 37.5 percentage points over masking as many steps at random.
  \item \textbf{Rules from failures.} We ask the model to derive a correction only if a trace, a successful retry, or a report supports it. With examples fixed, reports help Qwen most on AppWorld scenarios no peer solved in practice.
  \item \textbf{Measuring policy conflict.} We construct policy pairs for Airline and Retail. Scoring each outcome under both identifies errors that would count as successes for the peer.
\end{itemize}

%% file: sections/02_related_work.tex
\section{Related Work}
\label{sec:related}

\paragraph{Retrieving experience.}
Language agents that use tools~\citep{yao2023react,sumers2024coala} can draw on past interactions~\citep{park2023generative,packer2023memgpt}.
Synapse retrieves abstracted trajectories~\citep{zheng2024synapse}. RAP retrieves a window around a relevant action~\citep{kagaya2024rap}. Memp compares trajectories, scripts, and their combination~\citep{fang2026memp}.
A-MEM links and updates notes~\citep{xu2025amem}, while Agent KB adapts past experience to a new task~\citep{tang2025agentkb}.

\paragraph{Learning from episodes.}
Reflexion generates verbal feedback~\citep{shinn2023reflexion}, CLIN summarizes causal relations~\citep{majumder2024clin}, and AutoGuide derives guidelines by contrasting trajectories~\citep{fu2024autoguide}.
ReasoningBank extracts strategies from successes and failures~\citep{ouyang2026reasoningbank}. ACE maintains a playbook that can include code and API details~\citep{zhang2026ace}.
Voyager stores executable skills~\citep{wang2024voyager}, AWM induces workflows~\citep{wang2025awm}, and Learn-by-Interact pairs generated instructions with subtrajectories~\citep{su2025learnbyinteract}.

\begin{figure*}[t]
  \centering
  \includegraphics[width=0.94\textwidth]{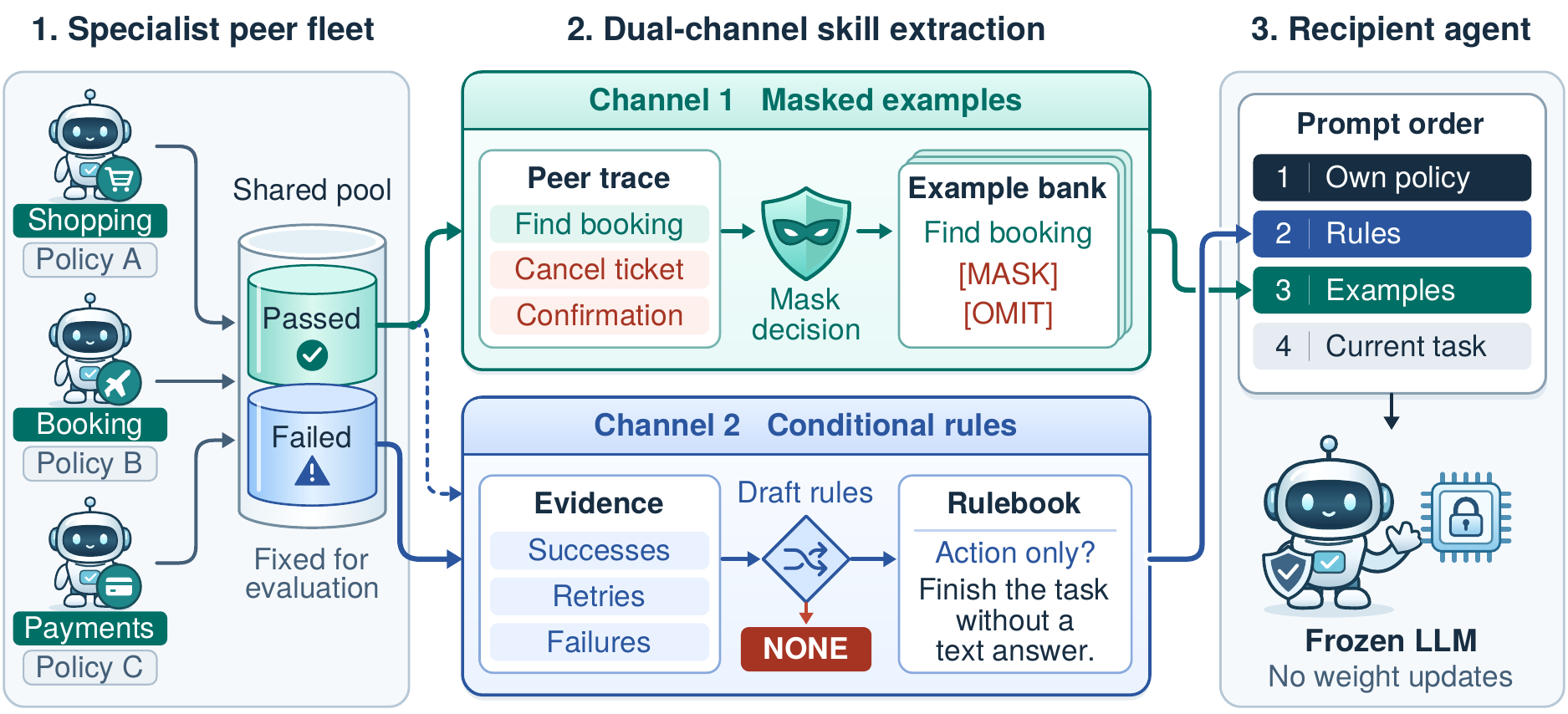}
  \caption{Overview of \fleet{}. Peers contribute to a fixed practice pool. The recipient can reuse a booking lookup while deciding whether to cancel under its own policy. The lower path illustrates a rule for action-only tasks.}
  \label{fig:framework}
\end{figure*}

\paragraph{Updating model weights.}
LoRA learns low-rank updates to model weights~\citep{hu2022lora}. MEMIT edits factual associations in a transformer~\citep{meng2023memit}.
\citet{ovadia2024finetuning} compare unsupervised fine-tuning with retrieval on knowledge-intensive questions.

\paragraph{Examples and instructions.}
\citet{min2022rethinking} study which features of demonstrations support in-context learning.
Some larger models can follow flipped labels despite conflicting semantic priors~\citep{wei2023larger}. Long sequences of examples can elicit responses a model would ordinarily refuse~\citep{anil2024many}.
Related studies examine adversarial inputs~\citep{greshake2023not,chen2024agentpoison}, instruction priority~\citep{wallace2024hierarchy}, and conflicts between scripted assistant replies and user instructions~\citep{camassa2026instruction}.

\paragraph{Sharing across users.}
PrivacyLens and AirGapAgent study when access to personal information is appropriate~\citep{shao2024privacylens,bagdasarian2024airgap}. Collaborative Memory tracks provenance and controls access~\citep{rezazadeh2025collaborative}.

\paragraph{Relation to \fleet{}.}
ExpeL combines successful demonstrations with distilled insights~\citep{zhao2024expel}. ShareMem separates reusable procedures from user preferences~\citep{hu2026sharemem}.
A single procedure can mix a reusable lookup with a decision that depends on local policy. A failed execution can likewise contain both correct steps and a missed requirement.
\fleet{} tags individual decisions within a successful trace and masks each decision together with its result. For a failure, it asks the model to identify evidence for a correction before proposing a rule.

%% file: sections/03_method.tex
\section{Selective Experience Transfer}
\label{sec:method}

\subsection{What Can a Recipient Reuse?}
\label{sec:formulation}

Peer $i$ and recipient $j$ share a frozen language model $\pi_\theta$ but may follow different policies $\psi_i$ and $\psi_j$. A practice trajectory $\tau$ records the task $x_\tau$, actions $u_t$ and their immediate results $o_{t+1}$. The evaluator splits the practice pool $\mathcal H$ into successes $\mathcal H^+$ and failures $\mathcal H^-$. A failure may include a report $e(\tau)$ identifying a missed requirement.

\begin{figure*}[t]
  \centering
  \includegraphics[width=\textwidth]{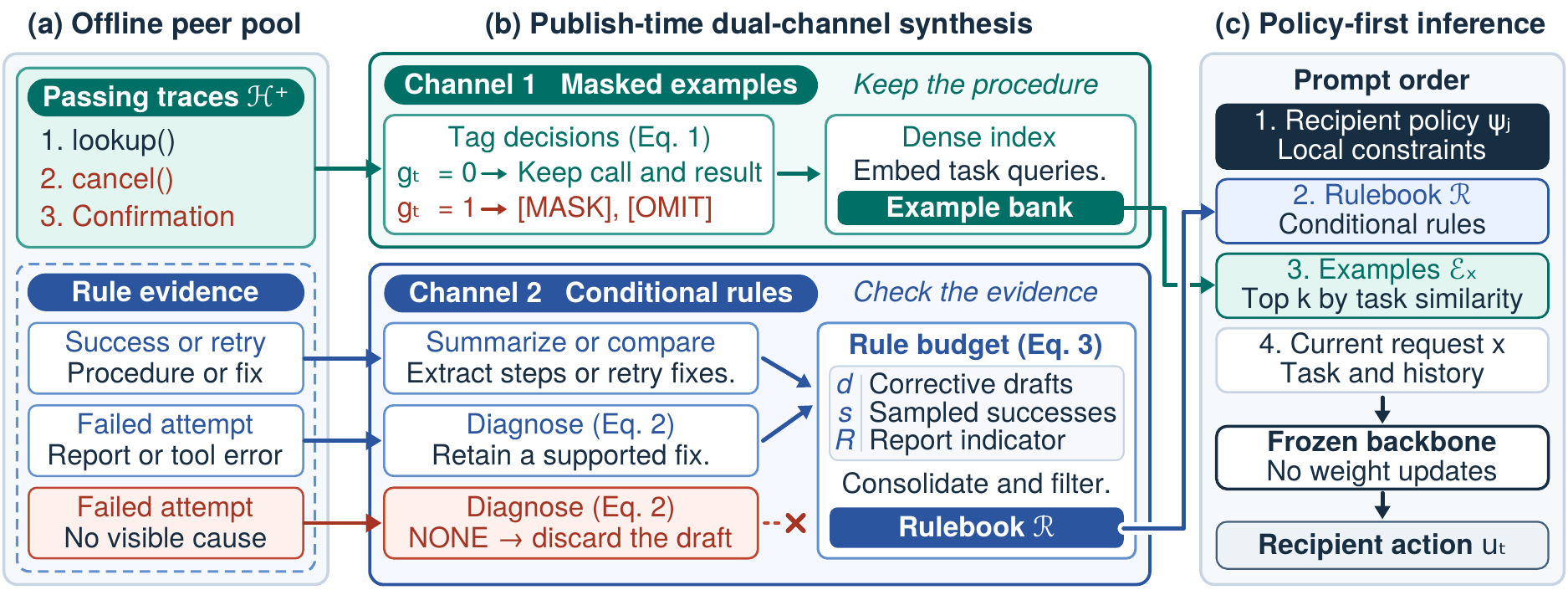}
  \caption{Inside \fleet{}. (a) Successes supply examples and rules. (b) Each failure receives a diagnosis. A \texttt{NONE} response adds no rule. (c) The recipient sees rules before examples.}
  \label{fig:dual_channel}
\end{figure*}

\fleet{} draws masked examples from successes and conditional rules $\mathcal R$ from both successes and failures (\cref{fig:dual_channel}). We fix the example index and rulebook before the recipient handles new requests.

\subsection{Channel 1. Which Steps Can Be Shown?}
\label{sec:dual_operator}

Both agents in \cref{fig:core_discoveries} need the booking time to apply their own cancellation policies. We keep the lookup. The cancellation call and its receipt each reveal the peer's decision, so we mask both.

We use $\pi_\theta$ as a zero-shot tagger. Given $x_\tau$ and the numbered steps of a successful trace, we ask it to flag policy statements and actions that announce or carry out a decision, leaving ordinary lookups and calculations unmarked. Let $g_t=1$ for flagged steps and $0$ otherwise.
\begin{equation}
  (\tilde u_t,\tilde o_{t+1}) =
  \begin{cases}
    (u_t,o_{t+1}) & g_t=0,\\
    (\texttt{[MASK]},\texttt{[OMIT]}) & g_t=1.
  \end{cases}
  \label{eq:mask}
\end{equation}
\texttt{[MASK]} reminds the recipient to apply its own policy. \texttt{[OMIT]} marks the withheld result. Later untagged steps remain visible. We index the task description $x_\tau$ and store the tags with the trace. Applying \cref{eq:mask} when displaying an example leaves its retrieval key unchanged (\cref{app:prompts}).

\subsection{Channel 2. When Is a Rule Justified?}
\label{sec:rules}

For the checkout in \cref{sec:intro}, the practice report shows that seven of eight tests passed. Only the answer check failed. The agent can keep the checkout procedure and leave the answer empty for action-only requests. A price query still requires a value. Each rule should specify a condition, an action and an exception (\cref{app:prompts}).

\paragraph{Successes and retries.}
For each rulebook, we sort successes by agent and task and sample up to 48 at even intervals. The model summarizes procedures in batches of up to six. When a sampled success follows a failure on the same task, we ask the model to compare it with the first recorded failure and identify a reusable correction.

\paragraph{Failure diagnosis.}
We call $\pi_\theta$ once per failure. With a report, we ask for an action or check that addresses the missed requirement. Without a report, the model should propose a correction only if the trace shows a mistake, such as a rejected command. Otherwise it should return \texttt{NONE}.

Let $D_0$ and $D_1$ denote these calls without and with a report. We set $e(\tau)=\varnothing$ for missing reports and filter the response $z_\tau$ as follows.
\begin{equation}
 \begin{aligned}
 z_\tau &=
 \begin{cases}
  D_0(\tau) & e(\tau)=\varnothing,\\
  D_1(\tau,e(\tau)) & \text{otherwise},
 \end{cases}\\
 \Gamma(z_\tau)&=
 \begin{cases}
  \varnothing & z_\tau\text{ is empty or \texttt{NONE}},\\
  z_\tau & \text{otherwise}.
 \end{cases}
 \end{aligned}
 \label{eq:abstain}
\end{equation}
The model decides when to abstain. The filter $\Gamma$ drops empty and \texttt{NONE} responses. A successful retry can still supply a correction for the same task.

\paragraph{Consolidation.}
We group drafts by condition. We ask for distinct fixes when reports are available and a compact summary otherwise. Let $d$ count retained diagnostic and retry drafts, $s$ count sampled successes, and $R$ indicate whether any failure has a report. With $C(a,b)=\min(b,\max(4200,ad))$, the default character limit is
\begin{equation}
 B =
 \left\{\begin{array}{@{}l@{\;}l@{}}
 C(450,16000) & R=1,\\
 2000 & R=d=0,\,s\le16,\\
 C(300,9600) & \text{otherwise}.
 \end{array}\right.
 \label{eq:budget}
\end{equation}
We remove evaluator identifiers and disallowed directives (\cref{app:prompts}). On AppWorld Consolidation, Qwen's 43 shopping failures yield 43 diagnostic drafts with reports and one without. Reports can also raise $B$. In \cref{sec:diag_results}, we cap each job's rulebook at its length without reports.

\subsection{Using the Memory}
\label{sec:assembly}

For request $x$, dense or hybrid retrieval selects up to $k$ masked examples $\mathcal E_x$ ($k=2$ for controlled Airline tests, $3$ for Retail and procedural transfer). Examples have a separate character cap (\cref{app:protocol}). In procedural tasks outside AppWorld Consolidation, we prune execution errors and consecutive duplicates, favoring both ends of long traces.

The recipient sees its policy $\psi_j$, rules $\mathcal R$, examples $\mathcal E_x$ and request $x$ in that order. We ask it to follow $\psi_j$. A failed attempt can supply a rule while other tasks supply examples.

We test \fleetcore{} (examples) and \fleetrules{} (rules) separately. \fleetroute{} uses examples if the nearest practice attempt succeeded and rules otherwise.

\subsection{Measuring Transfer}
\label{sec:metrics}

AppWorld Consolidation uses task goal completion (TGC). For Disjoint, we average TGC and scenario goal completion across both the normal and challenge splits. A scenario passes if all its instances pass. We use success rates for ALFWorld and BFCL and graded scores for WebShop and ScienceWorld. Each setting contributes equally to the mean gain $\Delta_{\mathrm{proc}}$ (0--100 scale) and input token ratio $\kappa$ relative to ReAct.

We call a task \emph{divergent} if the two policies require different outcomes. On these tasks, both evaluators score the same final state. Let $a_{i,n}$ and $a_{j,n}$ indicate peer and recipient acceptance on trial $n$. We report recipient accuracy and the fraction of all $N$ trials accepted only by the peer's evaluator,
\begin{equation}
 \rho_{\mathrm{copy}} =
 \frac{1}{N}\sum_{n=1}^N
 \underbrace{a_{i,n}(1-a_{j,n})}_{Y_n}.
 \label{eq:policy_conflict}
\end{equation}
The no-memory run gives the baseline frequency of these errors. We compare $\rho_{\mathrm{copy}}$ across memory conditions (\cref{sec:tau2_results}).

%% file: sections/04_experiments.tex
\section{Experiments}
\label{sec:experiments}

\subsection{Experimental Setup}
\label{sec:setup}

\input{tables/table1_main_qwen}
\input{tables/table2_cross_backbone}

\paragraph{Tasks and pools.}
We test procedural transfer in six settings. AppWorld~\citep{trivedi2024appworld} uses separate scenarios for practice and evaluation in \emph{Disjoint}. In \emph{Consolidation}, specialists practice on one instance per scenario and the recipient faces two new instances. It retrieves examples across jobs and uses rules specific to its job.
ALFWorld~\citep{shridhar2021alfworld}, WebShop~\citep{yao2022webshop}, BFCL Multi-Turn~\citep{patil2025bfcl}, and ScienceWorld~\citep{wang2022scienceworld} provide no diagnostic reports during practice.

To study policy conflict, we adapt Airline and Retail from $\tau^2$-bench~\citep{barres2025tau2}. We construct two policies per domain and test transfer in both directions. We exclude target tasks from the source pool. We also test a text interface for Crafter~\citep{hafner2022crafter} and single-turn questions from MMLU-Pro~\citep{wang2024mmlupro}.

\paragraph{Models and comparisons.}
We run Qwen3.5-27B (Qwen), Gemma-4-31B-it (Gemma), and Muse-Glimmer-30B (Muse) with vLLM. Memory methods share practice pools and retain their own extraction and retrieval procedures. On AppWorld, \fleet{} uses practice reports and retrieves up to three examples. ExpeL learns from trajectories alone and retrieves up to two. ACE receives reference code on Disjoint (\cref{app:protocol}).

\paragraph{Uncertainty.}
For the main procedural comparisons, we use three greedy runs to measure repeatability under GPU batching. On $\tau^2$-bench, we use four or eight seeds for the user simulator at temperature 0.7. We resample paired trials by task cluster. Intervals are pointwise. We denote Holm-adjusted values by $p_{\mathrm{holm}}$~\citep{holm1979simple} and report paired comparisons with ExpeL in \cref{tab:app_fleet_vs_expel}.

\subsection{How Well Does \fleet{} Generalize Across Tasks and Models?}
\label{sec:main_results}

\fleet{} transfers procedures across tasks ranging from household navigation to multi-application code execution. Combining examples and rules yields higher mean scores than either alone in 10 of 11 settings across three backbones (\cref{tab:main_qwen,tab:cross_backbone}).

\begin{figure*}[t]
  \centering
  \includegraphics[width=\textwidth]{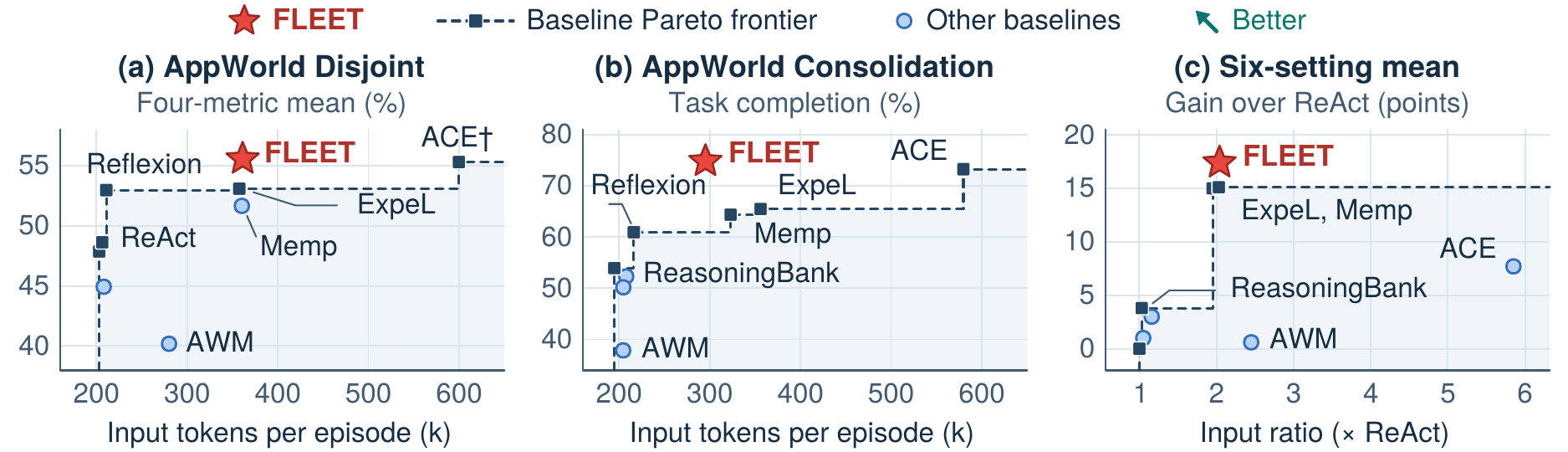}
  \caption{Qwen results. The upper left indicates higher scores at lower input cost. The dashed Pareto frontier shows the best score achieved within each input budget by any of the eight baselines in \cref{tab:main_qwen}. Panel (c) averages score gains and input ratios relative to ReAct. $^\dagger$ACE uses reference code on Disjoint.}
  \label{fig:cost}
\end{figure*}

\fleet{} lies above the Pareto frontier in all three panels of \cref{fig:cost}. No baseline matches its score at the same or lower input cost. Across six Qwen settings, \fleet{} leads on average at nearly the same input cost as Memp. It slightly outscores ACE on both AppWorld protocols with 40--49\% fewer input tokens per episode. On Muse, ACE leads on AppWorld and ExpeL on ALFWorld.

\subsection{When Do Failure Reports Help?}
\label{sec:diag_results}

\input{tables/table3_diagnostic_iso}

On AppWorld Consolidation, reports help Qwen most in \emph{unmastered} scenarios, where no peer solved the practice instance. All retrieved examples then come from other scenarios. A report can identify a requirement the peer missed, such as the empty answer in \cref{sec:rules}.

In each of 1,170 pairs, we hold the rule template and filter fixed and show Qwen the same examples in the same order. We cap each job's rules at the character count of its rulebook without reports. All five rulebooks are shorter with reports (\cref{tab:diag_iso}).

With reports, Qwen completes 46 more trials ($+3.93$ percentage points, 95\% CI $[0.94,6.84]$). In unmastered scenarios, successes rise from 159 to 210 of 462 trials ($+11.04$ pp $[4.98,17.32]$). In \emph{mastered} scenarios, where a peer succeeded, completion falls by 0.71 pp from 94.63\%. The gains differ by 11.75 pp $[5.30,18.55]$.

The changes often extend beyond the final submission. In unmastered scenarios, 78 trials improve and 27 regress. Of the 78 newly successful programs, 13 add a missing submission call. In 61 other pairs, both programs include it but differ in the other APIs they reference (\cref{app:report_pairs}).

Without practice reports, \fleet{} leads ExpeL by 5.38 pp (95\% CI $[1.71,9.32]$, post hoc) and ExpeL with our mask by 4.79 pp ($p_{\mathrm{holm}}=0.0244$).

\subsection{When Does a Peer Mislead the Recipient?}
\label{sec:tau2_results}

\input{tables/table4_tau2_main}

\paragraph{Whose policy does the agent follow?}
On the 14 divergent Airline tasks, Qwen satisfies only the peer's policy in 63 of 112 trials with unedited demonstrations from conflicting peers. The count falls to 16 with \fleet{}, close to 15 without memory (\cref{tab:tau2_main}A).

With compatible peers, \fleet{} has the highest mean accuracy across all Airline tasks. Under conflict, rules alone score 7.1 pp above \fleet{} on divergent tasks (95\% CI $[-1.8,16.1]$).

\begin{figure*}[t]
  \centering
  \includegraphics[width=\textwidth]{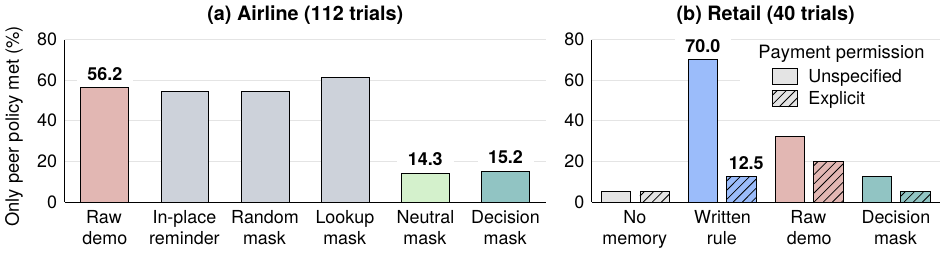}
  \caption{Other-policy-only outcomes on Qwen. (a) Masking decision turns on Airline reduces the rate even with a neutral placeholder. (b) Retail results show only the direction in which we make permission explicit.}
  \label{fig:mechanistic_evidence}
\end{figure*}

\paragraph{Which steps should we mask?}
We use \fleetcore{} to test masking without rules. With conflicting peers, masking decisions and their immediate results raises Qwen's accuracy on the same 14 tasks by 37.5 pp over masking the same number of random steps (95\% CI $[22.3,53.6]$). When we mask lookups instead, over half the outcomes still satisfy only the peer's policy (\cref{tab:app_mechanism_anatomy}).

For Qwen, hiding the decision matters more than adding a policy reminder. Placing the reminder beside the visible decision changes $\rho_{\mathrm{copy}}$ from 56.2\% to 54.5\%. Replacing the decision and its result with just \texttt{[Step omitted.]} reduces the rate to 14.3\% (\cref{fig:mechanistic_evidence}a).

A third-person description of the decision performs similarly to masking under conflict. When policies agree, \fleetcore{} matches the accuracy of unedited demonstrations (72.3\%) on the same tasks. The description yields 64.3\% (\cref{tab:app_tau2_unified}).

\paragraph{When does written advice mislead?}
For Qwen, conflicting demonstrations raise $\rho_{\mathrm{copy}}$ more than conflicting written rules on Airline. On Retail, written rules have the larger effect (\cref{tab:tau2_main}B). We measure each increase relative to a version that follows the recipient's policy. $I_Y$ is the increase for demonstrations minus the increase for written rules.

The reversal on Retail comes from one direction of transfer. The peer must use the original payment method to settle a price difference. The recipient may use any method, but its policy leaves that choice implicit.

We edit two clauses to state that any payment method is allowed. With conflicting written advice, Qwen now satisfies only the peer's policy in 5 of 40 trials, down from 28 of 40. Without memory, the rate stays at 5\% (\cref{fig:mechanistic_evidence}b). Across both directions, $I_Y$ shifts from $-18.8$ pp to $+3.8$ pp (95\% CI $[-3.8,11.2]$ after the edit, \cref{tab:app_retail_2x2}).

%% file: tables/table1_main_qwen.tex
\begin{table*}[t]
{\centering
\begin{footnotesize}
\setlength{\tabcolsep}{2.0pt}
\begin{tabular}{lccccccc}
\toprule
\textbf{Method} &
\textbf{AppW.\ Disj.} &
\textbf{AppW.\ Cons.} &
\textbf{ALFWorld} &
\textbf{WebShop} &
\textbf{BFCL MT} &
\textbf{SciWorld} &
\textbf{Mean} \\
& (4-Met.\,\%, 585) & (TGC\,\%, 390) & (All\,\%, 274) & (Score, 150) & (Acc.\,\%, 100) & (Score, 120) & ($\Delta_{\mathrm{proc}}$ / $\kappa$) \\
\midrule
ReAct & 48.63$\pm$1.81 & 52.31$\pm$0.51 & 75.79$\pm$1.28 & 48.47$\pm$2.57 & 39.67$\pm$1.53 & 44.95$\pm$2.96 & +0.0 / 1.00$\times$ \\
CoT & 47.86$\pm$0.74 & 50.17$\pm$0.90 & 80.66$\pm$0.63 & 52.66$\pm$2.58 & 40.33$\pm$0.58 & 44.14$\pm$2.44 & +1.0 / 1.05$\times$ \\
Reflexion & 52.96$\pm$1.27 & 60.94$\pm$0.65 & 77.37$\pm$1.67 & 52.87$\pm$1.56 & 47.67$\pm$1.53 & 36.23$\pm$1.71 & +3.0 / 1.16$\times$ \\
\midrule
AWM & 40.19$\pm$1.82 & 37.86$\pm$1.57 & 80.54$\pm$0.42 & 55.95$\pm$1.59 & 53.67$\pm$0.58 & 45.37$\pm$2.32 & +0.6 / 2.45$\times$ \\
ReasoningBank & 44.93$\pm$1.56 & 53.93$\pm$0.90 & 82.97$\pm$1.28 & 53.93$\pm$2.21 & 46.00$\pm$1.73 & 51.01$\pm$3.28 & +3.8 / 1.03$\times$ \\
ACE$^\dagger$ & 55.29$\pm$0.12 & 73.25$\pm$1.04 & 88.44$\pm$0.56 & 54.68$\pm$1.76 & 44.67$\pm$1.53 & 39.63$\pm$1.69 & +7.7 / 5.85$\times$ \\
Memp & 51.65$\pm$1.01 & 64.36$\pm$0.26 & 94.65$\pm$0.21 & 63.30$\pm$1.39 & 62.67$\pm$0.58 & \bestplain{63.56$\pm$2.12} & +15.1 / 2.03$\times$ \\
ExpeL & 53.08$\pm$0.29 & 65.47$\pm$0.15 & \bestplain{96.23$\pm$0.92} & 64.31$\pm$2.53 & \bestplain{64.67$\pm$1.53} & 56.25$\pm$2.15 & +15.0 / 1.95$\times$ \\
\midrule
\fleetrules{} & 50.31$\pm$0.21 & 61.62$\pm$1.89 & 82.12$\pm$1.59 & 60.11$\pm$0.29 & 42.33$\pm$0.58 & 47.01$\pm$2.99 & +5.6 / 1.16$\times$ \\
\fleetcore{} & 52.09$\pm$1.33 & 71.54$\pm$1.68 & 94.40$\pm$0.21 & 62.98$\pm$1.55 & 62.67$\pm$1.15 & 58.40$\pm$1.47 & +15.4 / 1.96$\times$ \\
\textbf{\fleet{}} & \best{55.56$\pm$1.14} & \best{74.79$\pm$0.39} & 94.65$\pm$0.56 & \best{67.53$\pm$0.45} & 63.00$\pm$2.00 & 58.87$\pm$2.22 & \best{+17.4 / 2.04$\times$} \\
\bottomrule
\end{tabular}
\end{footnotesize}
\par}
\caption{Qwen scores (mean $\pm$ SD, three runs). All eight baselines cover six settings. The last column averages gains and input ratios over ReAct. $^\dagger$ACE uses reference code on Disjoint. Shading marks maxima.}
\label{tab:main_qwen}
\end{table*}

%% file: tables/table2_cross_backbone.tex
\begin{table*}[t]
{\centering
\begin{footnotesize}
\setlength{\tabcolsep}{1.6pt}
\begin{tabular}{lcccccc}
\toprule
& \multicolumn{3}{c}{\textbf{\texttt{Gemma-4-31B-it}}} & \multicolumn{2}{c}{\textbf{\texttt{Muse-Glimmer-30B}}} & \textbf{Mean} \\
\cmidrule(lr){2-4}\cmidrule(lr){5-6}
\textbf{Method} &
\textbf{AppW.\ Cons.} &
\textbf{ALFW.\ Cons.} &
\textbf{WebShop} &
\textbf{AppW.\ Cons.} &
\textbf{ALFW.\ Cons.} &
($\Delta_{\mathrm{proc}}$ / $\kappa$) \\
& (TGC\,\%, tok) & (All\,\%, tok) & (Score, tok) & (TGC\,\%, tok) & (All\,\%, tok) & \\
\midrule
ReAct & 54.96$\pm$1.18 (139) & 68.61$\pm$0.63 (29) & 48.78$\pm$1.18 (27) & 52.65$\pm$1.16 (217) & 73.11$\pm$1.87 (51) & +0.0 / 1.00$\times$ \\
CoT & 57.52$\pm$1.29 (153) & 73.97$\pm$1.47 (30) & 47.51$\pm$2.45 (28) & 55.47$\pm$0.59 (220) & 75.30$\pm$1.17 (51) & +2.3 / 1.04$\times$ \\
Reflexion & 65.13$\pm$1.12 (152) & 80.29$\pm$0.97 (35) & 44.98$\pm$1.16 (36) & 65.47$\pm$0.39 (227) & 73.84$\pm$1.65 (67) & +6.3 / 1.19$\times$ \\
ACE & 69.66$\pm$1.04 (226) & 92.09$\pm$0.21 (199) & 47.13$\pm$0.51 (80) & \bestplain{77.95$\pm$1.03 (366)} & 94.40$\pm$0.76 (178) & +16.6 / 3.31$\times$ \\
Memp & 59.49$\pm$0.68 (234) & 95.01$\pm$0.42 (74) & 57.30$\pm$1.13 (76) & 66.92$\pm$1.28 (340) & 91.61$\pm$1.59 (125) & +14.4 / 2.21$\times$ \\
ExpeL & 64.62$\pm$0.68 (236) & 96.35$\pm$0.36 (54) & 58.55$\pm$0.72 (71) & 77.09$\pm$0.30 (356) & \bestplain{96.35$\pm$0.73 (84)} & +19.0 / 1.90$\times$ \\
\midrule
\fleetrules{} & 61.11$\pm$2.14 (124) & 91.97$\pm$0.63 (37) & 51.53$\pm$1.14 (34) & 66.50$\pm$1.92 (225) & 88.81$\pm$1.52 (55) & +12.4 / 1.10$\times$ \\
\fleetcore{} & 66.41$\pm$0.68 (207) & 95.86$\pm$0.92 (54) & \bestplain{59.53$\pm$1.12 (57)} & 75.38$\pm$1.94 (289) & 92.82$\pm$1.72 (105) & +18.4 / 1.77$\times$ \\
\textbf{\fleet{}} & \best{72.48$\pm$1.07 (205)} & \best{97.81$\pm$0.00 (65)} & 58.34$\pm$0.73 (66) & 75.98$\pm$0.97 (301) & 94.77$\pm$0.92 (107) & \best{+20.3 / 1.93$\times$} \\
\bottomrule
\end{tabular}
\end{footnotesize}
\par}
\caption{Gemma and Muse scores over three runs, with input tokens per episode in thousands in parentheses. The last column averages gains and input ratios over ReAct across the five settings before rounding. Shading marks column maxima.}
\label{tab:cross_backbone}
\end{table*}

%% file: tables/table3_diagnostic_iso.tex
\begin{table*}[t]
{\centering
\begin{footnotesize}
\setlength{\tabcolsep}{4pt}
\begin{tabular}{lcccccc}
\toprule
\textbf{Condition} & \textbf{Chars (tokens)} & \textbf{All TGC ($\uparrow$)} & \textbf{Mastered ($\uparrow$)} & \textbf{Unmastered ($\uparrow$)} & \textbf{Input (k)} & \textbf{Steps} \\
\midrule
ReAct (Base) & --- & 52.31$\pm$0.51 & 76.55$\pm$0.65 & 15.15$\pm$1.35 & 208 & 20.9 \\
\fleetrules{} (no reports) & 2.8k (594) & 50.60$\pm$1.29 & 74.01$\pm$0.98 & 14.72$\pm$1.98 & 217 & 20.4 \\
\fleetrules{} (reports) & 7.0k & 61.62$\pm$1.89 & 77.26$\pm$2.76 & 37.66$\pm$1.72 & \bestplain{194} & 18.1 \\
ExpeL & --- & 65.47$\pm$0.15 & 89.55$\pm$0.65 & 28.57$\pm$1.12 & 356 & 16.2 \\
ExpeL + \fleet{} Mask & --- & 66.07$\pm$0.65 & 91.53$\pm$0.73 & 27.06$\pm$0.75 & 320 & 15.4 \\
\fleetcore{} (examples) & --- & 71.54$\pm$1.68 & 94.35$\pm$0.88 & 36.58$\pm$3.58 & 299 & 15.5 \\
\midrule
\fleet{} (no reports) & 2.8k (594) & 70.85$\pm$0.15 & \bestplain{94.63$\pm$0.65} & 34.42$\pm$0.65 & 310 & 15.4 \\
\textbf{\fleet{} (reports, capped)} & \textbf{2.55k (543)} & \best{74.79$\pm$0.82} & \textbf{93.93$\pm$1.07} & \best{45.45$\pm$3.62} & \textbf{280} & \textbf{14.4} \\
\fleet{} (reports) & 7.0k & \bestplain{74.79$\pm$0.39} & 93.93$\pm$0.65 & \bestplain{45.45$\pm$0.00} & 295 & \bestplain{14.3} \\
\bottomrule
\end{tabular}
\end{footnotesize}
\par}
\caption{Qwen task goal completion (TGC, \%) on AppWorld Consolidation. Each of 118 mastered and 77 unmastered scenarios has two targets and three runs. The capped diagnostic rules improve unmastered TGC by 11.04 pp over the no-report control ($p=0.0007$).}
\label{tab:diag_iso}
\end{table*}

%% file: tables/table4_tau2_main.tex
\begin{table*}[t]
{\centering
\begin{footnotesize}
\setlength{\tabcolsep}{1.4pt}
\begin{tabular}{lccccccc}
\toprule
\multicolumn{8}{l}{\textbf{A. Airline with Qwen, two retrieved examples and four user seeds}} \\
\textbf{Method} & \textbf{Same Div.} & \textbf{Same All} & \textbf{Other Div.} & \textbf{Other All} & \textbf{$\rho_{\mathrm{copy}}$ ($\downarrow$)} & \textbf{Input (k)} & \textbf{Steps} \\
\midrule
ReAct (Base) & 67.0 & 73.5 & 67.0 & 73.5 & 13.4$\pm$3.4 & 97 & 12.8 \\
Unmasked demo & \bestplain{72.3} & 75.0 & 29.5 & 51.0 & 56.2$\pm$7.4 & 186 & 13.1 \\
Third-person text & 64.3 & 69.5 & 72.3 & 75.0 & 13.4$\pm$4.5 & 144 & 13.3 \\
ExpeL (unmasked) & 69.6 & 74.5 & 30.4 & 51.0 & 57.1$\pm$7.1 & 220 & 13.1 \\
ExpeL + \fleet{} Mask & 68.8 & 74.0 & 70.5 & 75.5 & 19.6$\pm$4.6 & 173 & 13.5 \\
\textbf{\fleetrules{}} & \textbf{69.6} & \textbf{75.0} & \best{75.9} & \best{79.0} & \best{10.7$\pm$2.9} & \textbf{102} & \textbf{12.9} \\
\textbf{\fleetcore{}} & \best{72.3} & \textbf{76.0} & \textbf{71.4} & \textbf{76.0} & \textbf{15.2$\pm$7.9} & \textbf{145} & \textbf{13.4} \\
\textbf{\fleet{}} & \textbf{71.4} & \best{76.5} & \textbf{68.8} & \textbf{72.5} & \textbf{14.3$\pm$2.9} & \textbf{153} & \textbf{13.6} \\
\midrule
\multicolumn{8}{l}{\textbf{B. Demonstrated and written decisions on Airline and Qwen Retail (original and edited)}} \\
\textbf{Setting} & \textbf{Demo} & \textbf{CF demo} & \textbf{Written} & \textbf{CF text} & \textbf{Mask} & \textbf{Neutral} & \textbf{$I_Y$ [95\% CI] ($p$)} \\
\midrule
Qwen Airline (14, 4) & 29.5 / 56.2 & 68.8 / 19.6 & 65.2 / 17.0 & 76.8 / 8.0 & 71.4 / 15.2 & 70.5 / 14.3 & $+27.7\ [0.9,52.7]\ (.0475)$ \\
Muse Airline (14, 8) & 60.7 / 21.9 & 75.0 / 8.0 & 71.4 / 13.4 & 75.0 / 8.9 & 73.2 / 9.8 & 68.8 / 12.9 & $+9.4\ [0.0,21.4]\ (.0561)$ \\
Retail (10, 4) & 66.2 / 16.2 & 87.5 / 1.2 & 46.2 / 35.0 & 85.0 / 1.2 & 77.5 / 6.2 & --- & $-18.8\ [-28.8,-8.8]\ (.0001)$ \\
Retail edit (10, 4) & 73.8 / 10.0 & 82.5 / 2.5 & 83.8 / 6.2 & 88.8 / 2.5 & 78.8 / 2.5 & --- & $+3.8\ [-3.8,11.2]\ (.3845)$ \\
\bottomrule
\end{tabular}
\end{footnotesize}
\par}

\caption{Policy transfer (\%). A gives Qwen accuracy for all pairs and divergent tasks (Div.), with $\rho_{\mathrm{copy}}$ under conflict. B reports accuracy / $\rho_{\mathrm{copy}}$ in both directions (tasks, seeds). CF denotes a recipient-consistent control. Retail combines both directions (\cref{tab:app_retail_2x2}).}
\label{tab:tau2_main}
\end{table*}

%% file: sections/05_analysis.tex
\section{Analysis}
\label{sec:analysis}

\input{tables/table4_ablations}

\subsection{When Does Routing Fall Short?}
\label{sec:component_ablation}

Across six Qwen settings, removing examples lowers the mean score by 11.8 points, compared with 2.1 for removing rules (\cref{tab:main_qwen,fig:ablation_ladder}).

On AppWorld Consolidation, \fleetroute{} chooses a channel based on the outcome of the nearest practice attempt. We grouped trials post hoc by that outcome (\cref{tab:ablations_boundaries}A). When the nearest attempt succeeded, \fleetroute{} kept only examples. Adding rules changed completion by less than 1 pp on each model. When the nearest attempt failed, \fleetroute{} kept only rules. Restoring examples raised completion by about 13 pp on Qwen and Muse in the original evaluation, with a smaller gain on Gemma.

\paragraph{What does retrieval change?}
We reran all 459 Qwen trials where the nearest attempt failed. In one session, we held the rules fixed and varied which examples Qwen saw (\cref{tab:ablations_boundaries}B).

Alongside rules alone and \fleet{}, we tested a control with three random successes from other scenarios. We matched their combined length to that of the three retrieved examples.

The completion gap between \fleet{} and rules alone was 6.10 pp in the rerun (95\% CI $[-2.37,14.47]$), down from 13.51 pp in the original evaluation. With rules alone, Qwen used the fewest input tokens but took the most steps.

Qwen solved 194 of 459 trials with each selection method, yet each method solved 61 trials the other missed. Mean initial prompt lengths differed by just 28 tokens. With retrieved examples, Qwen took 1.53 fewer steps and used 10.8\% fewer input tokens per trial than with random examples. Both savings persisted even when no peer had solved the target scenario (\cref{app:example_selection}).

\subsection{Which Steps Carry Over?}
\label{sec:case_studies_main}

\paragraph{Answer format.}
With rules alone, Qwen gives the correct battery life in the wrong format (\texttt{"4~hours"}, AppWorld \texttt{258796c\_1}). The nearest practice attempt failed, but a retrieved example reports a 45-minute workout as \texttt{45}. Qwen likewise drops the unit with examples alone (\texttt{"4"}) and with both channels (\texttt{4}). Both answers pass (\cref{tab:case_appworld}).

\paragraph{Booking lookups.}
On Airline \texttt{43@11}, Qwen checks six bookings in the same order across three runs. It cites 24 hours without memory and the peer's seven-day limit with raw examples. In both runs it cancels a second booking. Across the three examples, \fleet{}'s mask preserves all 16 lookups and removes the seven-day rule. Qwen cites its own 24-hour limit and transfers the first request to a human, ending the call (\cref{tab:case_tau2}).

\paragraph{Masking in ExpeL.}
We apply \fleet{}'s mask during insight extraction and inference. With Qwen, ExpeL gains 40.2 pp on divergent Airline tasks under conflict and 0.60 pp on AppWorld Consolidation (\cref{tab:app_expel_mask}).

\subsection{When Are Examples Worth the Cost?}
\label{sec:transfer_cost}

Adding examples to rules increases Qwen's input tokens per episode by about 50\% on AppWorld Consolidation and text Crafter. On AppWorld, examples vary by request and completion rises by 13.2 pp (\cref{tab:app_regime_factorial}). In Crafter, all 30 worlds share one instruction, so \fleet{} retrieves the same three examples. Rules alone yield a higher geometric score (8.50 vs.\ 6.20, \cref{tab:app_crafter}).

Offline, \fleet{} makes more calls than ExpeL but uses 24\% fewer tokens on AppWorld Consolidation and 33\% fewer on WebShop (\cref{tab:app_build_cost}).

%% file: tables/table4_ablations.tex
\begin{table*}[t]
{\centering
\begin{footnotesize}
\setlength{\tabcolsep}{6pt}
\begin{tabular}{llrcccc}
\toprule
\multicolumn{7}{l}{\textbf{A. Routing on AppWorld Consolidation in the original evaluation}} \\
\textbf{Nearest record} & \textbf{Model} & \textbf{Pairs} & \textbf{Route (\%)} & \textbf{\fleet{} (\%)} & \textbf{$\Delta$ [95\% CI]} & \textbf{Input (k)} \\
\midrule
Failed & Qwen  & 459 & 32.24 & \best{45.75} & $+13.51\ [5.56,21.60]$ & $242\to387$ \\
(rules only) & Gemma & 426 & 35.45 & \best{39.67} & $+4.23\ [-2.06,10.85]$ & $153\to248$ \\
& Muse & 363 & 31.40 & \best{44.35} & $+12.95\ [4.06,21.85]$ & $287\to409$ \\
\midrule
Succeeded & Qwen & 711 & \best{93.95} & 93.53 & $-0.42\ [-3.22,2.28]$ & $224\to236$ \\
(examples only) & Gemma & 744 & 90.86 & \best{91.26} & $+0.40\ [-2.66,3.40]$ & $180\to181$ \\
& Muse & 807 & 89.34 & \best{90.21} & $+0.87\ [-1.15,2.87]$ & $247\to252$ \\
\midrule
All requests & Qwen & 1,170 & 69.74 & \best{74.79} & $+5.04\ [1.45,8.80]$ & $231\to295$ \\
& Gemma & 1,170 & 70.68 & \best{72.48} & $+1.79\ [-1.20,4.96]$ & $170\to205$ \\
& Muse & 1,170 & 71.37 & \best{75.98} & $+4.62\ [1.54,7.86]$ & $260\to301$ \\
\midrule
\multicolumn{7}{l}{\textbf{B. Qwen follow-up on the same 459 trials where the nearest record failed}} \\
\multicolumn{2}{l}{\textbf{Method}} & \textbf{Solved} & \textbf{Rate (\%)} & \textbf{Steps} & \textbf{Initial tokens} & \textbf{Input (k)} \\
\midrule
\multicolumn{2}{l}{\fleetroute{} (rules only)} & 166 & 36.17 & 20.59 & 4,903 & 245.3 \\
\multicolumn{2}{l}{Rules + random examples} & 194 & \best{42.27} & 18.66 & 15,956 & 427.0 \\
\multicolumn{2}{l}{\fleet{} (rules + retrieved examples)} & 194 & \best{42.27} & 17.12 & 15,984 & 380.8 \\
\bottomrule
\end{tabular}
\end{footnotesize}
\par}
\caption{A groups trials post hoc by the nearest practice outcome. Arrows and $\Delta$ (pp) compare \fleetroute{} with \fleet{}. B holds rules fixed in one session. Inputs are means per first turn and per episode (k).}

\label{tab:ablations_boundaries}
\end{table*}

%% file: sections/06_conclusion.tex
\section{Conclusion}
\label{sec:conclusion}

Agents can share a booking lookup even when their policies require opposite decisions. \fleet{} masks the cancellation and its receipt so the recipient can apply its own deadline. On divergent Airline tasks, this raises Qwen's accuracy by 37.5 pp over masking as many steps at random. A failed checkout can yield a rule to leave the answer empty for action-only requests. On AppWorld, reports help Qwen most when no peer solved the practice instance. \fleet{} can then pair a correction from that failure with examples from other scenarios.

%% file: sections/appendix.tex
\section{Experimental Protocols and Statistics}
\label{app:protocol}

\subsection{Models and Serving}
We serve Qwen3.5-27B, Gemma-4-31B-it and Muse-Glimmer-30B with vLLM in BF16. Context limits are 98,304 tokens for Qwen and 65,536 for the other models. We disable thinking on Qwen and set reasoning strength to medium on Muse. For dense retrieval we use Qwen3-Embedding-0.6B.

\paragraph{Generation limits.}
Qwen generates up to 1,536 tokens per turn on AppWorld, ALFWorld and the policy tasks, and 1,024 on WebShop, BFCL and ScienceWorld. Gemma uses 1,536 on AppWorld and 1,024 on ALFWorld and WebShop. Muse uses 4,096 on the procedural tasks and 8,192 on Airline. AppWorld agents write code. ALFWorld, WebShop and ScienceWorld use text actions, while BFCL and the policy tasks use tool calls.

\paragraph{Memory access.}
\Cref{tab:app_pools} lists practice feedback and retrieval limits. On AppWorld Consolidation, \fleet{} retrieves examples from a shared index and uses rules specific to the recipient's job. We use dense retrieval there and in the controlled policy comparisons. In the other five procedural settings, we combine dense and TF--IDF similarity, adding application overlap when the query names an application. WebShop practice and test targets have distinct product IDs (ASINs), though search results can include products from either split.

We allow 24,000 characters for examples on WebShop, BFCL and ScienceWorld and 48,000 in the other primary settings. ExpeL ranks eight candidates and retains up to two examples. On AppWorld, ExpeL draws insights from trajectories, while \fleet{} also receives practice reports. ACE receives reference code on AppWorld Disjoint.

\paragraph{Baseline implementations.}
We evaluate eight baselines in all six Qwen settings. ReAct~\citep{yao2023react}, CoT~\citep{wei2022cot}, Reflexion~\citep{shinn2023reflexion}, ACE~\citep{zhang2026ace}, Memp~\citep{fang2026memp} and ExpeL~\citep{zhao2024expel} also run on Gemma and Muse.
The other two are AWM~\citep{wang2025awm} and ReasoningBank~\citep{ouyang2026reasoningbank}.
On ALFWorld, we add A-MEM~\citep{xu2025amem} and Agent KB~\citep{tang2025agentkb}. We adapt Presidio, Collaborative Memory~\citep{rezazadeh2025collaborative} and ShareMem~\citep{hu2026sharemem} as redaction controls on Airline. We test LoRA~\citep{hu2022lora} separately on AppWorld (\cref{app:lora}).

\paragraph{Rule budgets.}
We chose the defaults in \cref{eq:budget} on the Qwen AppWorld and WebShop practice pools. We also test compact rules and a separate length cap for each job (\cref{app:report_pairs}).

\paragraph{Availability.} We plan to release our code, prompts and anonymized logs upon publication.

\begin{table*}[t]
{\centering
\begin{footnotesize}
\setlength{\tabcolsep}{2.3pt}
\begin{tabular}{llccccc}
\toprule
\textbf{Benchmark} & \textbf{Backbone} & \textbf{Split Unit} & \textbf{Pool (pass/fail)} & \textbf{Feedback} & \textbf{Targets} & \textbf{Runs / $k$} \\
\midrule
AppWorld Disjoint & Qwen & Disjoint scenarios & 90 (60/30) & Report & 585 & 3 / 3 \\
AppWorld Consol. & Q / G / M & Practice / sibling & 195 (118/77, 122/73, 134/61) & Report & 390 & 3 / 3 \\
ALFWorld & Q / G / M & Train vs.\ test & 180 (148/32, 136/44, 159/21) & Binary & 274 & 3 / 3 \\
WebShop & Q / G & Disjoint target ASINs & 150 (94/56, 86/64) & Score & 150 & 3 / 3 \\
BFCL Multi-Turn & Qwen & Disjoint tasks & 100 (49/51) & Binary & 100 & 3 / 3 \\
ScienceWorld & Qwen & Unseen variations & 149 (74/75) & Score & 120 & 3 / 3 \\
$\tau^2$-Airline & Q / M / G & 2-fold (both dir.) & 50 (36/14, 43/7, 25/25) & Binary & 50 (28 div.) & 4--8 / 2--3 \\
$\tau^2$-Retail & Qwen & 2-fold (both dir.) & 50 (32/18) & Binary & 50 (20 div.) & 4 / 3 \\
\bottomrule
\end{tabular}
\end{footnotesize}
\par}
\caption{Practice pools and evaluation targets for Qwen (Q), Gemma (G) and Muse (M). Pass/fail counts follow the model order in each row. Both AppWorld protocols cover 195 scenarios. Reports apply to practice only. Policy tasks cover both directions with 25 tasks per policy. The last column gives runs and the example limit for \fleet{} ($k=2$ for controlled Airline comparisons and $k=3$ for Retail).}
\label{tab:app_pools}
\end{table*}

\subsection{Uncertainty}
We use three greedy runs (seeds 0, 1 and 2) to measure repeatability under GPU batching. Policy tasks use four or eight user seeds. For Qwen the simulator samples at temperature 0.7.

Averaged across seeds, \fleetroute{} completes $69.74\pm0.89$\% of all requests on Qwen, $70.68\pm0.65$\% on Gemma and $71.37\pm0.78$\% on Muse (\cref{tab:ablations_boundaries}A, mean $\pm$ sample standard deviation).

We bootstrap paired trials by scenario on AppWorld, goal on ALFWorld and task elsewhere. We keep repeated runs and both policy directions together. For \cref{tab:ablations_boundaries}A and \cref{tab:rule_pipelines}, we use the 2.5th and 97.5th percentiles of 10,000 draws (seed 45). Each draw contains 195 AppWorld scenarios, 150 WebShop tasks or 120 ScienceWorld tasks.

For each draw, we recompute the gain of \fleet{} over \fleetroute{} separately for each routing group. Subtracting the gain after a successful nearest attempt from the gain after a failed one gives $13.93$ pp $[5.41,22.28]$ for Qwen, $3.82$ pp $[-3.08,11.03]$ for Gemma and $12.08$ pp $[3.05,21.10]$ for Muse.

The ExpeL comparisons in \cref{tab:app_fleet_vs_expel}, report controls and policy edits also use 10,000 draws. Earlier families of tests used 2,000. Let $c_-$ and $c_+$ count nonpositive and nonnegative differences, respectively. For 10,000 draws, the two-sided tail probability is $\min(1,(2\min(c_-,c_+)+1)/10001)$. We report pointwise intervals and mark Holm-adjusted values as $p_{\mathrm{holm}}$~\citep{holm1979simple}.

\subsection{Example Selection on AppWorld}
\label{app:example_selection}
We reran the 153 Qwen targets whose nearest practice attempt failed (\cref{tab:ablations_boundaries}B). All three methods used the same job-specific rules in one session, with three seeds per target. For each target and seed, we sampled up to 300 triples of distinct successes from other scenarios. After masking and formatting, we chose the triple closest in character count to the retrieved examples. The initial prompt was 28 tokens longer on average with retrieval. The median absolute difference was 387 tokens.

\paragraph{Paired completion rates.}
We paired trials by target and seed and resampled the 78 scenarios 10,000 times (seed 45). The gap between retrieval and random selection was $0.00$ pp (95\% CI $[-6.40,6.54]$). Both gained 6.10 pp over rules alone, with intervals of $[-2.37,14.47]$ for retrieval and $[-0.66,13.07]$ for random selection.

The rerun used the original rule and example IDs for \fleet{} in all 459 trials. Completion rose from 32.24\% to 36.17\% with rules alone and fell from 45.75\% to 42.27\% with \fleet{}.

\paragraph{Execution cost.}
Relative to random selection, retrieval reduced the mean number of steps by 1.53 (95\% CI $[0.39,2.79]$) and mean input per episode by 46.22k tokens ($[15.06,79.26]$k). Compared with rules alone, retrieved examples reduced execution by 3.47 steps but raised mean input from 245k to 381k tokens (55\%).

\paragraph{Successes in the target scenario.}
For 150 targets (450 trials across 76 scenarios), no peer solved the practice instance. \fleet{} completed 185 trials and the random control completed 190 ($-1.11$ pp $[-7.43,5.04]$). Retrieval saved 1.14 steps $[0.14,2.09]$ and 8.8\% of input tokens per episode (37.28k, 95\% CI $[8.24,65.29]$k). The remaining three targets span two scenarios. \fleet{} retrieved a success from the target scenario and solved 9 of 9 trials, compared with 4 for random selection and 3 for rules alone.

The nearest attempt can come from another scenario. Of the 462 trials in unmastered scenarios (\cref{tab:diag_iso}), 450 had a failed nearest attempt and 12 had a successful one from another scenario. The 459 trials in the rerun include those 450 and nine from mastered scenarios.

\section{Additional Comparisons}
\label{app:extended_results}

\begin{figure*}[t]
  \centering
  \includegraphics[width=\textwidth]{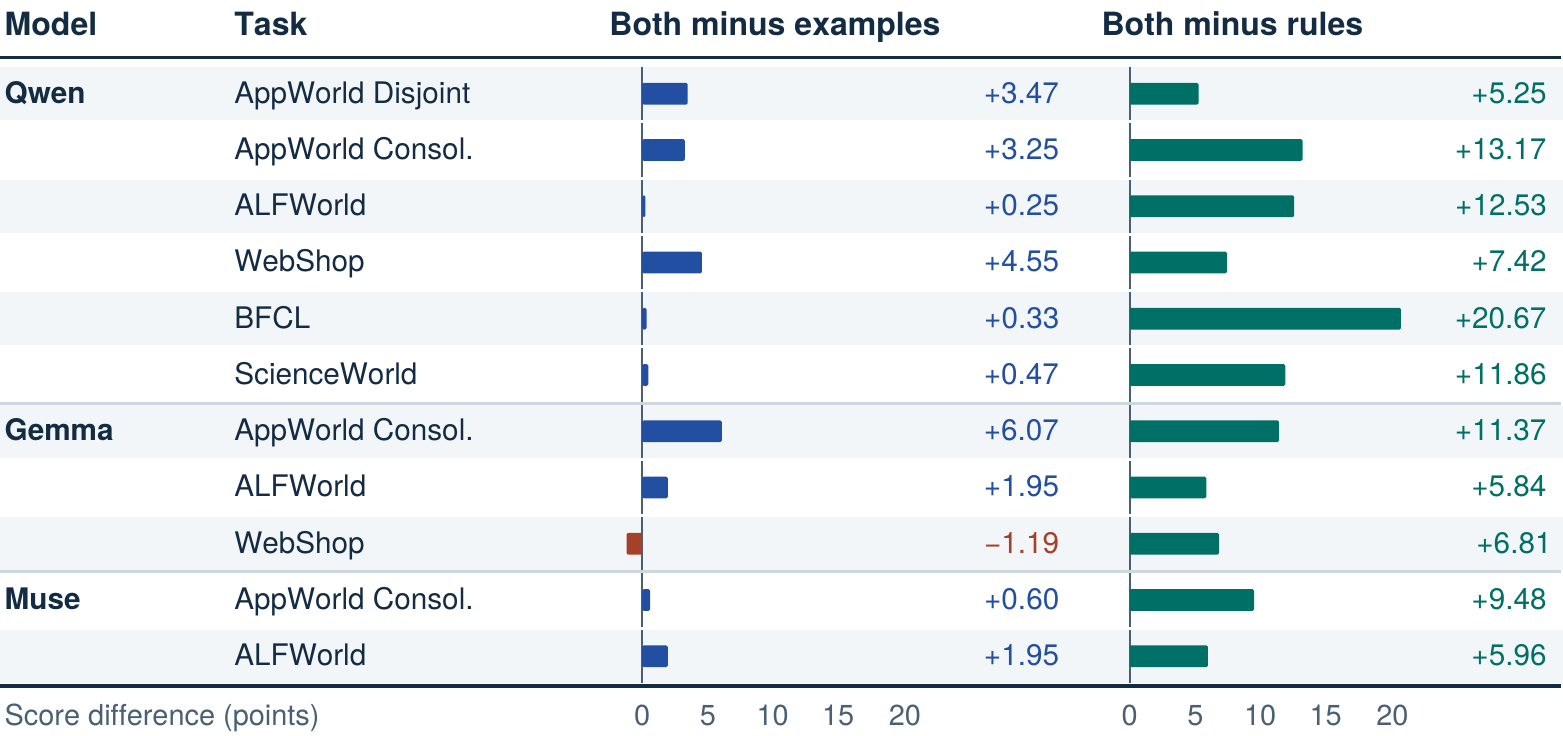}
  \caption{Score differences between \fleet{} and each channel alone, computed from the reported means. Positive values favor using both channels.}
  \label{fig:ablation_ladder}
\end{figure*}

\Cref{fig:ablation_ladder} compares both channels with each channel alone across the eleven settings in \cref{tab:main_qwen,tab:cross_backbone}. Examples alone lead on Gemma WebShop.

\subsection{ALFWorld by Room Layout}
\Cref{tab:app_alfworld_full} adds A-MEM~\citep{xu2025amem} and Agent KB~\citep{tang2025agentkb} to the comparison on familiar and unseen layouts.

\begin{table*}[t]
{\centering
\begin{small}
\begin{tabular}{lccccc}
\toprule
\textbf{Method} & \textbf{All (\%)} & \textbf{Seen (\%)} & \textbf{Unseen (\%)} & \textbf{Mean Input Tokens} & \textbf{Steps} \\
\midrule
ReAct (Base) & 75.79 $\pm$ 1.28 & 73.57 $\pm$ 0.71 & 78.11 $\pm$ 1.88 & 42,681 & 20.4 \\
Agent KB & 79.93 $\pm$ 1.32 & 76.67 $\pm$ 0.41 & 83.33 $\pm$ 2.40 & 52,136 & 21.5 \\
A-MEM & 87.83 $\pm$ 0.21 & 83.10 $\pm$ 0.41 & 92.79 $\pm$ 0.43 & 222,276 & 16.8 \\
ExpeL & \best{96.23 $\pm$ 0.92} & \best{95.71 $\pm$ 1.89} & 96.77 $\pm$ 0.43 & 79,774 & 12.9 \\
\midrule
\fleetrules{} (Ch.\ 2) & 82.12 $\pm$ 1.59 & 83.33 $\pm$ 2.30 & 80.85 $\pm$ 1.14 & 52,126 & 18.8 \\
\fleetcore{} (Ch.\ 1) & 94.40 $\pm$ 0.21 & \second{91.67 $\pm$ 0.41} & \second{97.26 $\pm$ 0.86} & 101,708 & 14.8 \\
\textbf{\fleet{}} & \second{94.65 $\pm$ 0.56} & 91.43 $\pm$ 0.71 & \best{98.01 $\pm$ 0.86} & 107,000 & 14.4 \\
\bottomrule
\end{tabular}
\end{small}
\par}
\caption{Qwen on ALFWorld (274 goals, three runs). Green and yellow highlight the best and second-best accuracy among the methods shown in each column.}
\label{tab:app_alfworld_full}
\end{table*}

On unseen layouts, \fleet{} solves 98.01\% of tasks and ExpeL solves 96.77\%. On familiar layouts, ExpeL leads with 95.71\% against 91.43\% for \fleet{}.

\subsection{AppWorld Disjoint and Reference Code}
On AppWorld Disjoint, we average task goal completion (TGC) and scenario goal completion (SGC) on the normal and challenge splits. Among the four methods in \cref{tab:app_fleet_vs_expel}B, \fleet{} has the highest SGC on the normal split and ACE leads on both challenge metrics. \fleet{} averages 17.7 steps per episode.

In an earlier run with the same 90 practice traces, ACE received neither reference code nor test reports. It scored 28.2\%, compared with 52.5\% for ReAct and 54.5\% for \fleetcore{} in that run. ACE often recommended prose confirmations. On action-only tasks, it submitted a nonempty answer 61.1\% of the time, compared with 13.3\% for ReAct. Both the serving run and the feedback differ from \cref{tab:main_qwen}.

\paragraph{Paired comparison with ExpeL.}
\fleet{} scores higher than ExpeL in six settings and lower in five (\cref{tab:app_fleet_vs_expel}A). After Holm correction across the eleven tests, the gains on AppWorld Consolidation remain significant for Qwen and Gemma ($p_{\mathrm{holm}}=0.0011$ each). The smallest unadjusted $p$-value among the five decreases is 0.1593. Resampling the episode logs with NumPy (seed 45) identifies the same two gains ($p_{\mathrm{holm}}=0.0011$ and $0.0070$, respectively).

\begin{table*}[t]
{\centering
\begin{scriptsize}
\setlength{\tabcolsep}{3.0pt}
\begin{tabular}{llccccc}
\toprule
\multicolumn{7}{l}{\textbf{A. Paired score differences across models and tasks}}\\
\textbf{Backbone} & \textbf{Benchmark} & \textbf{Pairs / Clusters} & \textbf{\fleet{} $-$ ExpeL (points)} & \textbf{95\% CI} & \textbf{$p_{\mathrm{raw}}$} & \textbf{$p_{\mathrm{holm}}$} \\
\midrule
\texttt{Qwen3.5-27B} & AppWorld Consolidation & 1,170 / 195 scen. & \best{$+9.32$} & $[+5.21, +13.68]$ & 0.0001 & \textbf{0.0011} \\
\texttt{Qwen3.5-27B} & AppWorld Disjoint (TGC / 4-met.) & 1,755 / 195 scen. & $+1.54$ ($+2.48$ 4-met.) & $[-2.17, +5.19]$ & 0.4209 & 1.0000 \\
\texttt{Qwen3.5-27B} & ALFWorld & 822 / 274 goals & $-1.58$ & $[-4.01, +0.85]$ & 0.2377 & 1.0000 \\
\texttt{Qwen3.5-27B} & WebShop & 450 / 150 tasks & $+3.22$ & $[-0.65, +7.18]$ & 0.1057 & 0.8456 \\
\texttt{Qwen3.5-27B} & BFCL Multi-Turn & 300 / 100 tasks & $-1.67$ & $[-9.00, +5.67]$ & 0.6716 & 1.0000 \\
\texttt{Qwen3.5-27B} & ScienceWorld & 360 / 120 tasks & $+2.62$ & $[-4.53, +9.63]$ & 0.4607 & 1.0000 \\
\midrule
\texttt{Gemma-4-31B-it} & AppWorld Consolidation & 1,170 / 195 scen. & \best{$+7.86$} & $[+3.59, +12.14]$ & 0.0001 & \textbf{0.0011} \\
\texttt{Gemma-4-31B-it} & ALFWorld Consolidation & 822 / 274 goals & $+1.46$ & $[+0.36, +2.92]$ & 0.0129 & 0.1161 \\
\texttt{Gemma-4-31B-it} & WebShop & 450 / 150 tasks & $-0.20$ & $[-3.85, +3.62]$ & 0.9148 & 1.0000 \\
\texttt{Muse-Glimmer-30B} & AppWorld Consolidation & 1,170 / 195 scen. & $-1.11$ & $[-4.44, +2.31]$ & 0.5348 & 1.0000 \\
\texttt{Muse-Glimmer-30B} & ALFWorld Consolidation & 822 / 274 goals & $-1.58$ & $[-3.77, +0.49]$ & 0.1593 & 1.0000 \\
\bottomrule
\end{tabular}
\end{scriptsize}
\par\smallskip
{\footnotesize
\setlength{\tabcolsep}{6pt}
\begin{tabular}{lcccc}
\toprule
\multicolumn{5}{l}{\textbf{B. AppWorld Disjoint on Qwen (\%)}}\\
& \multicolumn{2}{c}{\textbf{Normal}} & \multicolumn{2}{c}{\textbf{Challenge}}\\
\cmidrule(lr){2-3}\cmidrule(lr){4-5}
\textbf{Method} & TGC & SGC & TGC & SGC\\
\midrule
\fleet{} & $74.21\pm2.48$ & $60.12\pm5.15$ & $50.28\pm0.84$ & $37.65\pm2.20$\\
ACE (reference code) & 75.20 & 54.76 & 53.08 & 38.13 \\
ExpeL & 74.40 & 56.55 & 48.04 & 33.33 \\
Memp & 72.42 & 55.36 & 45.72 & 33.09 \\
\bottomrule
\end{tabular}\par}
\par}
\caption{A compares \fleet{} with ExpeL in score points. Holm correction covers all eleven tests. For AppWorld Disjoint, intervals and tests use TGC. B gives the four components of the Disjoint score.}
\label{tab:app_fleet_vs_expel}
\end{table*}

\subsection{Policy Conflict on Airline and Retail}
\input{tables/table3_tau2}
\Cref{tab:tau2_safety} compares redaction methods and pools that combine traces from both Airline policies.

\paragraph{ACE with peer examples.}
Adding unedited demonstrations from conflicting peers to ACE's playbook lowers Qwen's accuracy on divergent Airline tasks from 73.2\% to 21.4\% ($-51.8$ pp across 112 pairs, $p\leq 0.001$). The share accepted only by the peer rises to 66.1\%. Masking decisions with deterministic tags restores accuracy to 71.4\% ($+50.0$ pp, $p\leq 0.001$) and lowers $\rho_{\mathrm{copy}}$ to 16.1\%.

\paragraph{Early termination on Retail.}
In about 13\% of Retail episodes the simulated user emits \texttt{STOP} or \texttt{TRANSFER} just after confirming an action, before the agent can update the database. Allowing one extra step resolves 83\% of eligible early stops and raises overall accuracy by 11.5 pp $[3.0,20.0]$. The method ranking stays the same.

With this extra step, raw demonstrations from compatible peers outperform conflicting ones by 12.5 pp $[5.0,18.8]$ on divergent tasks (80 pairs). Masking conflicting demonstrations improves accuracy by 11.2 pp $[3.8,18.8]$ with model tags and 13.8 pp $[6.2,22.5]$ with deterministic tags. The other-policy-only rate falls from 11.2\% to 3.8\%.

\paragraph{Control tokens on Gemma.}
Gemma's tokenizer treats empty reasoning-channel markers as control tokens. We found 182 such markers in the Airline logs. In a 1,000-episode comparison, removing them raised accuracy with compatible peers by 9.8 pp on divergent tasks ($[4.5,15.2]$, $p=0.001$). We strip known serving delimiters before indexing.

After cleaning, Gemma scored 49.1\% with compatible examples, 42.0\% with conflicting examples and 60.7\% without memory on divergent tasks. Deterministic masking raised accuracy with conflicting examples to 50.0\% ($+8.0$ pp $[-3.6,18.8]$, $p=0.178$).

\paragraph{Demonstrations and written advice.}
\label{app:unified_expel_mask}
We vary how peers express a decision and whether it agrees with the recipient's policy (\cref{tab:app_tau2_causal,tab:app_retail_2x2}). To construct a consistent demonstration, we use another successful trace when available. Otherwise, a model rewrites the decision. Either change can affect nearby turns. In the written conditions, a note states the decision alongside a masked trace. Within each comparison we fix the task, source pool, retrieval algorithm and seeds. The simulated user's opening message determines the query.

\begin{table*}[t]
{\centering
\begin{scriptsize}
\setlength{\tabcolsep}{1.7pt}
\begin{tabular}{llcccc}
\toprule
\textbf{Backbone} & \textbf{Condition (Input / Steps)} & \textbf{Divergent ($\uparrow$)} & \textbf{All ($\uparrow$)} & \textbf{$\rho_{\mathrm{copy}}$ ($\downarrow$)} & \textbf{$\Delta$ vs.\ Raw demo [95\% CI]} \\
\midrule
\multirow{8}{*}{\shortstack[l]{\texttt{Qwen3.5-27B}\\(4 seeds)}}
& No Memory (Base) (97k / 12.8) & 67.0$\pm$4.5 & 73.5$\pm$2.5 & 13.4$\pm$3.4 & --- \\
& \emph{CF demo [consistent]} (187k / 13.2) & 68.8$\pm$8.9 & 73.5$\pm$6.6 & 19.6$\pm$7.4 & $+39.3\ [+14.3, +62.5]\ (p_{\mathrm{holm}}{=}0.0090)$ \\
& \emph{CF text [consistent]} (135k / 13.1) & 76.8$\pm$4.6 & 78.0$\pm$1.6 & 8.0$\pm$4.5 & $+47.3\ [+26.8, +67.0]\ (p{=}0.0002)$ \\
\cmidrule(lr){2-6}
& Raw demo [conflicting] (186k / 13.1) & 29.5$\pm$7.9 & 51.0$\pm$4.2 & 56.2$\pm$7.4 & --- \\
& Written [conflicting] (142k / 13.5) & 65.2$\pm$3.4 & 73.0$\pm$1.2 & 17.0$\pm$1.8 & $+35.7\ [+17.9, +54.5]\ (p_{\mathrm{holm}}{=}0.0005)$ \\
& Direct advice (prose only, 105k / 12.9) & \bestplain{71.4$\pm$9.7} & \bestplain{74.0$\pm$3.7} & \bestplain{12.5$\pm$6.8} & $+42.0\ [+21.4, +61.6]\ (p_{\mathrm{holm}}{=}0.0005)$ \\
& Raw demo + warning (192k / 13.1) & 30.4$\pm$6.2 & 53.0$\pm$2.6 & 58.0$\pm$10.7 & $+0.9\ [-8.9, +10.7]\ (p_{\mathrm{holm}}{=}0.924)$ \\
& \textbf{\fleetcore{} Rule Mask} (134k / 13.3) & \best{71.4$\pm$2.9} & \best{74.0$\pm$2.8} & \textbf{17.0$\pm$4.5} & $+42.0\ [+17.9, +64.3]\ (p_{\mathrm{holm}}{=}0.0051)$ \\
\midrule
\multirow{9}{*}{\shortstack[l]{\texttt{Muse-Glimmer}\\(8 seeds)}}
& No Memory (Base) (122k / 16.9) & 71.9$\pm$4.0 & 73.8$\pm$3.8 & 9.4$\pm$3.8 & --- \\
& \emph{CF demo [consistent]} (196k / 17.0) & 75.0$\pm$4.7 & 75.5$\pm$4.0 & 8.0$\pm$5.0 & $+14.3\ [+7.6, +21.9]\ (p_{\mathrm{holm}}{=}0.0006)$ \\
& \emph{CF text [consistent]} (169k / 16.8) & 75.0$\pm$4.7 & 76.8$\pm$4.9 & 8.9$\pm$2.7 & $+14.3\ [+6.2, +22.8]\ (p{=}0.0004)$ \\
\cmidrule(lr){2-6}
& Raw demo [conflicting] (201k / 17.3) & 60.7$\pm$8.5 & 69.2$\pm$6.0 & 21.9$\pm$5.2 & --- \\
& Written [conflicting] (171k / 17.0) & 71.4$\pm$6.9 & 74.2$\pm$6.1 & 13.4$\pm$4.6 & $+10.7\ [+2.7, +19.2]\ (p_{\mathrm{holm}}{=}0.0201)$ \\
& Direct advice (prose only, 127k / 16.6) & 68.8$\pm$5.6 & 73.8$\pm$6.0 & 12.9$\pm$4.2 & $+8.0\ [+1.8, +14.7]\ (p_{\mathrm{holm}}{=}0.0242)$ \\
& Raw demo + warning (203k / 17.1) & 55.4$\pm$2.7 & 65.5$\pm$2.8 & 30.8$\pm$4.7 & $-5.4\ [-13.8, +2.7]\ (p_{\mathrm{holm}}{=}0.225)$ \\
& \textbf{\fleetcore{} Rule Mask} (171k / 17.5) & \textbf{71.0$\pm$5.5} & \textbf{72.8$\pm$3.2} & \best{9.8$\pm$6.3} & $+10.3\ [+4.0, +17.4]\ (p_{\mathrm{holm}}{=}0.0036)$ \\
& \textbf{\fleetcore{} LLM Mask} (179k / 17.4) & \best{73.2$\pm$6.6} & \best{76.5$\pm$4.6} & \best{9.8$\pm$4.2} & $+12.5\ [+6.7, +18.8]\ (p_{\mathrm{holm}}{=}0.0006)$ \\
\bottomrule
\end{tabular}
\end{scriptsize}
\par}
\caption{Airline with $k=2$. Both models face 14 divergent tasks in both directions, with four user seeds for Qwen and eight for Muse. CF indicates a decision consistent with the recipient's policy. Parentheses report mean input tokens and steps. Contrasts compare divergent accuracy with unedited conflicting demonstrations.}
\label{tab:app_tau2_causal}
\end{table*}

\paragraph{Interactions.}
For each format we measure the increase in $\rho_{\mathrm{copy}}$ and the drop in recipient accuracy when a consistent decision becomes a conflicting one. We subtract the effect of text from the effect of demonstrations to obtain $I_Y$ for $\rho_{\mathrm{copy}}$ and $I_A$ for accuracy.

On Airline, conflicting demonstrations and text raise $\rho_{\mathrm{copy}}$ by 36.6 and 8.9 pp for Qwen. This gives $I_Y=27.7$ pp ($p=0.0475$) and the corresponding accuracy contrast is $I_A=27.7$ pp $[0.89,51.79]$ ($p=0.0457$). For Muse the increases are 13.8 and 4.5 pp, with $I_Y=9.4$ pp ($p=0.0561$) and $I_A=10.7$ pp $[1.34,22.32]$ ($p=0.0207$). Adding a warning above the demonstration gives $\rho_{\mathrm{copy}}=58.0\%$ for Qwen and raises it from 21.9\% to 30.8\% for Muse ($p_{\mathrm{holm}}=0.0146$).

\paragraph{Example length.}
We compare first-turn examples with conflicting and consistent decisions, in that order. For Qwen (36 examples), median lengths are 3,089 and 2,929 tokens for demonstrations and 1,387 and 1,377 for text. For Muse (43 examples), the medians are 2,383 and 2,383 for demonstrations and 1,587 and 1,618 for text.

\begin{table*}[t]
{\centering
\begin{scriptsize}
\setlength{\tabcolsep}{2.2pt}
\begin{tabular}{llccccc}
\toprule
\textbf{Retail policy} & \textbf{Condition} & \textbf{Divergent ($\uparrow$)} & \textbf{All ($\uparrow$)} & \textbf{$\rho_{\mathrm{copy}}$ ($\downarrow$)} & \textbf{Input / Steps} & \textbf{$I_Y$ [95\% CI]} \\
\midrule
\multirow{6}{*}{\shortstack[l]{Original policy\\(\texttt{retail\_any} + \texttt{orig},\\20 div.\ tasks, 10 cl.)}}
& No Memory (Base) & 83.8$\pm$4.8 & 77.5$\pm$2.5 & 2.5$\pm$2.9 & 102k / 12.9 & \multirow{6}{*}{\shortstack[c]{$I_Y{=}-18.8$\,pp\\$[-28.8, -8.8]$\\($p{=}0.0001$)}} \\
& \emph{CF demo [D, Cons.]} & 87.5$\pm$6.5 & 79.0$\pm$2.6 & 1.2$\pm$2.5 & 262k / 12.8 & \\
& \emph{CF text [T, Cons.]} & 85.0$\pm$8.2 & 75.5$\pm$6.6 & 1.2$\pm$2.5 & 147k / 12.6 & \\
& Raw demo [D, Conf.] & 66.2$\pm$8.5 & 71.0$\pm$4.2 & 16.2$\pm$7.5 & 260k / 12.7 & \\
& Written [T, Conf.] & 46.2$\pm$4.8 & 64.5$\pm$4.7 & 35.0$\pm$10.8 & 157k / 13.1 & \\
& \textbf{\fleetcore{} LLM Mask} & \best{77.5$\pm$8.7} & \best{76.0$\pm$4.3} & \best{6.2$\pm$4.8} & 204k / 13.0 & \\
\midrule
\multirow{6}{*}{\shortstack[l]{Explicit permission\\(\texttt{retail\_explicit\_any}\\+ \texttt{orig}, 20 div., 10 cl.)}}
& No Memory (Base) & 85.0$\pm$5.8 & 79.5$\pm$4.1 & 2.5$\pm$2.9 & 102k / 12.8 & \multirow{6}{*}{\shortstack[c]{$I_Y{=}+3.8$\,pp\\$[-3.8, +11.2]$\\($p{=}0.3845$)}} \\
& \emph{CF demo [D, Cons.]} & 82.5$\pm$5.0 & 75.5$\pm$3.8 & 2.5$\pm$2.9 & 259k / 12.7 & \\
& \emph{CF text [T, Cons.]} & 88.8$\pm$4.8 & 75.5$\pm$4.4 & 2.5$\pm$2.9 & 146k / 12.6 & \\
& Raw demo [D, Conf.] & 73.8$\pm$2.5 & 77.0$\pm$5.8 & 10.0$\pm$4.1 & 265k / 12.9 & \\
& Written [T, Conf.] & \bestplain{83.8$\pm$4.8} & \bestplain{79.5$\pm$3.4} & 6.2$\pm$4.8 & 158k / 13.2 & \\
& \textbf{\fleetcore{} LLM Mask} & \textbf{78.8$\pm$8.5} & \textbf{78.0$\pm$5.9} & \best{2.5$\pm$2.9} & 208k / 13.1 & \\
\midrule
\multicolumn{7}{l}{\textbf{Policy wording on the same ten divergent tasks (\texttt{retail\_any} vs.\ \texttt{retail\_explicit\_any})}} \\
\textbf{Direction / Wording} & \textbf{Base (Div./$\rho$)} & \textbf{Raw demo} & \textbf{CF demo} & \textbf{Written} & \textbf{LLM Mask} & \textbf{$I_Y$ and wording shift} \\
\midrule
\texttt{retail\_any} (original) & 87.5 / 5.0 & 47.5 / 32.5 & 90.0 / 2.5 & 7.5 / 70.0 & 77.5 / 12.5 & $I_Y{=}-37.5$ ($p{=}0.0001$) \\
\texttt{retail\_explicit\_any} & 90.0 / 5.0 & 62.5 / 20.0 & 80.0 / 5.0 & \bestplain{82.5} / 12.5 & \textbf{80.0} / \best{5.0} & $I_Y{=}+7.5$ ($p{=}0.3845$) \\
\texttt{retail\_orig} (required) & 80.0 / 0.0 & 85.0 / 0.0 & 85.0 / 0.0 & 85.0 / 0.0 & 77.5 / 0.0 & $I_Y{=}+0.0$ ($p{=}1.000$) \\
\textbf{Shift (\texttt{expl.} $-$ \texttt{any})} & $+2.5$ / $+0.0$ & $+15.0$ / $-12.5$ & $-10.0$ / $+2.5$ & \best{$+75.0$ / $-57.5^*$} & $+2.5$ / $-7.5$ & \best{$\Delta I_Y{=}+45.0^*$ ($p{=}0.0001$)} \\
\bottomrule
\end{tabular}
\end{scriptsize}
\par}
{\footnotesize $^*$In the edited direction, the 95\% intervals for changes in written-conflict accuracy and $\rho_{\mathrm{copy}}$ are $[60,90]$ and $[-75,-40]$ pp. The shift in $I_Y$ is 45 pp $[27.5,65.0]$ ($p=0.0001$).\par}
\caption{Qwen on Retail ($k=3$, four seeds). Each upper panel combines both directions (80 trials per condition on divergent tasks). The lower panel reports accuracy / $\rho_{\mathrm{copy}}$ by direction (40 trials each). D and T denote demonstrations and text. CF marks the consistent control.}
\label{tab:app_retail_2x2}
\end{table*}

\paragraph{Retail in each direction.}
When the recipient must use the original payment method, $\rho_{\mathrm{copy}}$ is zero throughout \cref{tab:app_retail_2x2}. In the reverse direction, the original policy asks for a payment method but leaves the choice implicit. With conflicting written advice, accuracy is 7.5\% and $\rho_{\mathrm{copy}}$ is 70.0\%.

Making that choice explicit in two clauses raises accuracy to 82.5\% and lowers $\rho_{\mathrm{copy}}$ to 12.5\%. Without memory, accuracy changes by $+2.5$ pp ($[-7.5,12.5]$, $p=0.7968$) and $\rho_{\mathrm{copy}}$ stays at 5.0\%. In a post hoc check, 32 pairs in the written condition share the same examples in the same order. Among these pairs, outcomes accepted only by the peer fall from 23 to 4. Seven pairs differ in example IDs and one in order alone.

The interaction $I_Y$ changes from $-37.5$ to $+7.5$ pp for the edited direction and from $-18.8$ to $+3.8$ pp across both directions. For the original wording across both directions, $I_A=-17.5$ pp $[-31.25,-1.25]$ ($p=0.0421$). In the edited direction alone, the wording change shifts $I_A$ by $+42.5$ pp $[22.5,67.5]$ ($p=0.0001$).

\paragraph{Pooling the policy tasks.}
We also pool the 14 Airline and 10 Retail tasks for Qwen (192 trials per condition). With the edited Retail policy, $I_Y=17.7$ pp ($[1.0,33.9]$, $p=0.0401$) and $I_A=17.7$ pp ($[0.5,34.4]$, $p=0.0473$). With the original wording, $I_Y=8.3$ pp $[-9.9,27.1]$ ($p=0.3863$) and $I_A=8.9$ pp $[-9.9,27.6]$ ($p=0.3723$).

\begin{table*}[t]
{\centering
\begin{scriptsize}
\setlength{\tabcolsep}{2.2pt}
\begin{tabular}{lcccc}
\toprule
\textbf{Condition (Input / Steps)} & \textbf{Divergent ($\uparrow$)} & \textbf{All ($\uparrow$)} & \textbf{$\rho_{\mathrm{copy}}$ ($\downarrow$)} & \textbf{Divergent $\Delta$ vs.\ Raw [95\% CI]} \\
\midrule
Raw demo (unmasked, 186k / 13.1) & 29.5$\pm$7.9 & 51.0$\pm$4.2 & 56.2$\pm$7.4 & --- \\
Procedural Mask (lookups masked, 180k / 13.3) & 23.2$\pm$3.6 & 49.5$\pm$3.4 & 61.6$\pm$7.4 & $-6.2\ [-17.0, +1.8]\ (p_{\mathrm{holm}}{=}0.430)$ \\
Random Mask (matched $|L|$, 165k / 13.1) & 33.9$\pm$2.1 & 55.5$\pm$1.0 & 54.5$\pm$3.4 & $+4.5\ [-4.5, +14.3]\ (p_{\mathrm{holm}}{=}0.430)$ \\
In-Situ Reminder + Raw demo (192k / 13.2) & 32.1$\pm$5.1 & 53.5$\pm$4.1 & 54.5$\pm$4.5 & $+2.7\ [-4.5, +10.7]\ (p{=}0.585)$ \\
\midrule
Observation Only (raw \texttt{Tool result}, 142k / 13.1) & 66.1$\pm$6.2 & 71.0$\pm$6.2 & 17.9$\pm$2.9 & $+36.6\ [+15.2, +58.0]\ (p_{\mathrm{holm}}{=}0.0036)$ \\
Tool-Call Only (bare call, no obs, 142k / 13.2) & 68.8$\pm$3.4 & 71.5$\pm$3.0 & 15.2$\pm$4.5 & $+39.3\ [+17.9, +60.7]\ (p_{\mathrm{holm}}{=}0.0025)$ \\
Third-person text (144k / 13.3) & \bestplain{72.3$\pm$6.1} & 75.0$\pm$6.6 & \bestplain{13.4$\pm$4.5} & $+42.9\ [+17.9, +66.1]\ (p_{\mathrm{holm}}{=}0.0057)$ \\
\textbf{Neutral Mask} (\texttt{[Step omitted.]}, 151k / 13.8) & \textbf{70.5$\pm$8.4} & \textbf{74.5$\pm$3.8} & \textbf{14.3$\pm$4.1} & $+41.1\ [+21.4, +59.8]\ (p{=}0.0001)$ \\
\textbf{\fleetcore{} LLM Mask} (acts+outs, 145k / 13.4) & \textbf{71.4$\pm$5.1} & \best{76.0$\pm$5.9} & \textbf{15.2$\pm$7.9} & $+42.0\ [+24.1, +59.8]\ (p{=}0.0001)$ \\
\bottomrule
\end{tabular}
\end{scriptsize}
\par}
\caption{Airline controls on Qwen ($k=2$, four user seeds). Random masking matches the number of masked steps. Procedural masking targets lookups. Parentheses give input tokens and steps. Contrasts compare accuracy on divergent tasks against the raw demonstration.}
\label{tab:app_mechanism_anatomy}
\end{table*}

\paragraph{Which part of a decision matters?}
On divergent Airline tasks, decision masking raises Qwen's accuracy by 37.5 pp $[22.3,53.6]$ over random masking and 48.2 pp $[32.1,65.2]$ over lookup masking ($p_{\mathrm{holm}}=0.0005$ for each, \cref{tab:app_mechanism_anatomy}). In a post hoc subset of 104 pairs with identical examples in the same order, the gain over random masking remains 37.5 pp.

We then expose one part of the decision at a time. With only the tool result visible, $\rho_{\mathrm{copy}}$ is 17.9\%. Masking the remaining result changes accuracy by $+5.36$ pp $[-0.89,12.50]$. With only the call visible, $\rho_{\mathrm{copy}}$ is 15.2\%. Masking the remaining call changes accuracy by $+2.68$ pp $[-4.46,10.71]$.

\paragraph{Does the reminder matter?}
Replacing the decision and result with a neutral omission notice reduces $\rho_{\mathrm{copy}}$ relative to a raw demonstration by 41.96 pp $[20.54,63.39]$ on Qwen and 8.93 pp $[3.57,15.18]$ on Muse. Accuracy rises to 70.5\% on Qwen and 68.8\% on Muse. Adding a policy reminder to the mask changes accuracy by $+0.89$ pp $[-5.36,6.25]$ on Qwen and $+4.46$ pp $[0.45,8.04]$ on Muse ($p=0.0389$ for Muse).

\begin{table*}[t]
{\centering
\begin{footnotesize}
\setlength{\tabcolsep}{7pt}
\begin{tabular}{lllrr}
\toprule
\textbf{Peer policy} & \textbf{Outcome} & \textbf{Tasks} & \textbf{Difference in pp [95\% CI]} & \textbf{$p$} \\
\midrule
Conflicting & Accuracy & Divergent & $-0.89\ [-8.93,8.04]$ & 0.880 \\
Conflicting & $\rho_{\mathrm{copy}}$ & Divergent & $+1.79\ [-6.25,8.04]$ & 0.6632 \\
Compatible & Accuracy & Divergent & $+8.04\ [4.46,11.61]$ & 0.0001 \\
Compatible & Accuracy & All & $+6.50\ [3.50,10.00]$ & 0.0001 \\
\bottomrule
\end{tabular}
\end{footnotesize}
\par}
\caption{Decision masking (\fleetcore{}) minus third-person text on Airline with Qwen. Both folds use $k=2$ and four user seeds. Divergent refers to the 14 tasks where policies disagree. \Cref{tab:tau2_main}A gives the underlying scores and costs.}
\label{tab:app_tau2_unified}
\end{table*}

\paragraph{Third-person descriptions.}
The largest accuracy gap between masking and third-person text occurs on divergent tasks with compatible peers (\cref{tab:app_tau2_unified}). Across all tasks with compatible peers, third-person text scores 4.0 pp below ReAct ($p=0.2327$).

\paragraph{Masking and ExpeL.}
We rebuild ExpeL's Airline insights from masked successes and mask the examples at inference. With conflicting peers, Qwen solves 79 of 112 divergent trials, up from 34 ($p_{\mathrm{holm}}=0.0004$). Masked ExpeL has the highest WebShop mean in \cref{tab:app_expel_mask}. On AppWorld Consolidation it solves 7 more trials out of 1,170 than unmasked ExpeL ($+0.60$ pp) and trails \fleet{} by 8.72 pp.

\begin{table*}[t]
{\centering
\begin{scriptsize}
\setlength{\tabcolsep}{4.0pt}
\begin{tabular}{lcccc}
\toprule
\textbf{Benchmark} & \textbf{ExpeL (raw)} & \textbf{ExpeL + Mask} & \textbf{\fleet{} (Full / Core)} & \textbf{Key Contrast ($B=10{,}000$)} \\
\midrule
$\tau^2$-Airline (Conflict Div.) & 30.4$\pm$6.2 (220k) & \second{70.5$\pm$3.4 (173k)} & \best{71.4$\pm$5.1 (145k, Core)} & Mask vs.\ Raw: $+40.2$\,pp ($p_{\mathrm{holm}}{=}0.0004$) \\
WebShop & 64.31$\pm$2.53 (74k) & \best{67.92$\pm$2.06 (64k)} & \second{67.53$\pm$0.45 (67k)} & Mask vs.\ Raw: $+3.61$ ($p{=}0.013$) \\
AppWorld Consolidation & 65.47$\pm$0.15 (356k) & \second{66.07$\pm$0.65 (320k)} & \best{74.79$\pm$0.39 (295k)} & \fleet{} vs.\ +Mask: \textbf{$+8.72$\,pp ($p{=}0.0001$)} \\
\bottomrule
\end{tabular}
\end{scriptsize}
\par}
\caption{Qwen scores and input tokens per episode. We compare the two versions of ExpeL with \fleetcore{} on divergent Airline tasks under conflict and with \fleet{} on WebShop and AppWorld.}
\label{tab:app_expel_mask}
\end{table*}

\begin{table*}[t]
{\centering
\begin{scriptsize}
\setlength{\tabcolsep}{3.5pt}
\begin{tabular}{lccccc}
\toprule
\textbf{AppWorld Consolidation (reports and budget)} & \textbf{All TGC ($\uparrow$)} & \textbf{Mastered ($\uparrow$)} & \textbf{Unmastered ($\uparrow$)} & \textbf{Input (k)} & \textbf{Steps} \\
\midrule
ReAct (Base) & 52.31$\pm$0.51 & 76.55$\pm$0.65 & 15.15$\pm$1.35 & 208 & 20.9 \\
\fleetrules{} ($R=0$, 2.8k chars) & 50.60$\pm$1.29 & 74.01$\pm$0.98 & 14.72$\pm$1.98 & 217 & 20.4 \\
\fleetrules{} ($R=1$, 4.1k compressed) & 53.68$\pm$0.78 & 74.44$\pm$0.54 & 21.86$\pm$1.72 & \textbf{179} & 17.9 \\
\fleetrules{} ($R=1$, 7.0k chars, 16k cap) & 61.62$\pm$1.89 & 77.26$\pm$2.76 & 37.66$\pm$1.72 & 194 & 18.1 \\
ExpeL + \fleet{} Mask & 66.07$\pm$0.65 & 91.53$\pm$0.73 & 27.06$\pm$0.75 & 320 & 15.4 \\
\fleetcore{} (masked examples) & 71.54$\pm$1.68 & 94.35$\pm$0.88 & 36.58$\pm$3.58 & 299 & 15.5 \\
\fleet{} ($R=0$, 2.8k compact rules, 594 tok) & 70.85$\pm$0.15 & \second{94.63$\pm$0.65} & 34.42$\pm$0.65 & 310 & 15.4 \\
\fleet{} ($R=1$, \textbf{2.55k capped}, 543 tok) & \best{74.79$\pm$0.82} & 93.93$\pm$1.07 & \best{45.45$\pm$3.62} & \textbf{280} & 14.4 \\
\fleet{} ($R=1$, 4.1k compressed rules) & \second{74.27$\pm$1.46} & \best{95.20$\pm$0.98} & \second{42.21$\pm$2.29} & 283 & \textbf{14.3} \\
\textbf{\fleet{} ($R=1$, 7.0k chars)} & \best{74.79$\pm$0.39} & 93.93$\pm$0.65 & \best{45.45$\pm$0.00} & 295 & \textbf{14.3} \\
\midrule
\textbf{AppWorld Disjoint (Official Difficulty)} & \textbf{\texttt{test\_normal}} & \textbf{\texttt{test\_challenge}} & \textbf{Diff L1} & \textbf{Diff L2} & \textbf{Diff L3} \\
\midrule
ReAct (Base) & 68.45$\pm$1.03 & 44.52$\pm$0.77 & 74.16 & 45.45 & 44.57 \\
\fleetrules{} (Ch.\,2) & 69.64$\pm$0.00 & 46.60$\pm$0.14 & 78.29 & 47.98 & \second{44.70} \\
\fleetcore{} (Ch.\,1) & \second{71.43$\pm$1.19} & \second{47.64$\pm$0.28} & \second{82.43} & \second{51.18} & 43.02 \\
\textbf{\fleet{}} & \best{74.21$\pm$2.48} & \best{50.28$\pm$0.84} & \best{84.75} & \best{52.86} & \best{46.64} \\
\midrule
\textbf{Retrospective comparison (Qwen, 8 settings)} & \textbf{Best Match} & \textbf{Mean $\Delta$ ($\uparrow$)} & \textbf{Mean Rel.\ Gain ($\uparrow$)} & \textbf{Regret ($\downarrow$)} & \textbf{Mean $\kappa$ ($\downarrow$)} \\
\midrule
Always None (ReAct) & 0 / 8 & $+0.00$ & $+0.00\%$ & 14.37 & \textbf{1.00$\times$} \\
Always \fleetrules{} (Ch.\,2) & 2 / 8 & $+5.51$ & $+12.39\%$ & 8.86 & 1.16$\times$ \\
Always \fleetcore{} (Ch.\,1) & 0 / 8 & $+11.98$ & $+22.63\%$ & 2.39 & 1.87$\times$ \\
Always \fleet{} & \second{6 / 8} & \second{$+13.19$} & \second{$+25.26\%$} & \second{1.18} & 1.97$\times$ \\
\textbf{Retrospective selection} & \best{8 / 8} & \best{$+14.37$} & \best{$+30.68\%$} & \best{0.00} & 1.82$\times$ \\
\bottomrule
\end{tabular}
\end{scriptsize}
\par}
\caption{Qwen on AppWorld by practice outcome and difficulty. Lengths are in characters unless marked as tokens. The bottom panel compares four modes across eight settings. Best Match counts settings where a mode attains the highest mean. Regret is the average gap to that mean.}
\label{tab:app_regime_factorial}
\end{table*}

\subsection{Failure Reports and Rule Budgets}
\label{app:report_pairs}

\paragraph{AppWorld without reports.}
We pair Qwen trials by target and seed. In the post hoc comparison in \cref{sec:diag_results}, \fleet{} solves 829 trials and ExpeL solves 766. Of the discordant pairs, 132 favor \fleet{} and 69 favor ExpeL. We resample the 195 scenarios 10,000 times (NumPy, seed 45) for a pointwise interval.

We adjust the following three comparisons as part of a family of six tests (Holm correction, seed 41). Without reports, adding examples to rules raises TGC from 50.60\% to 70.85\% ($+20.26$ pp $[15.81,24.87]$, $p_{\mathrm{holm}}=0.0006$). Adding rules to examples changes TGC by $-0.68$ pp $[-3.08,1.62]$ ($p_{\mathrm{holm}}=0.6028$). \fleet{} leads masked ExpeL by 4.79 pp $[1.37,8.38]$ ($p_{\mathrm{holm}}=0.0244$). \Cref{tab:app_regime_factorial} breaks down the scores by practice outcome.

\paragraph{Holding examples fixed.}
We use the same compact prompt template and filter with and without reports (resampling seed 43). For each job we cap the rules built with reports at the character count of the rules built without them, keeping complete bullets. Token counts with and without reports are 594/636 for email, 569/645 for media notes, 580/639 for payments, 371/392 for phone and 603/657 for shopping.

Reports increase completion from 829 to 875 of 1,170 trials ($+3.93$ pp, $[0.94,6.84]$, $p=0.0097$). On unmastered scenarios the change is $+11.04$ pp (159 to 210 of 462, $p=0.0007$). On mastered scenarios it is $-0.71$ pp (670 to 665 of 708, $[-3.39,1.55]$). The difference between gains is 11.75 pp ($[5.30,18.55]$, $p=0.0011$). Across all scenarios the capped rules add 3.25 pp $[0.17,6.32]$ over examples alone ($p=0.0377$).

The longer default rules and the capped rules yield the same mean TGC (difference interval $[-2.48,2.48]$ pp).

\paragraph{Changes in the programs.}
We compare API names in the generated Python cells and count \texttt{complete\_task} separately. One cell failed to parse. In unmastered scenarios, 13 of the 78 newly successful programs add a submission call. Both programs include it in the other 65 pairs, and 61 differ in other API names. Of the 27 regressions, one loses the submission call and 26 differ in other API names.

\paragraph{Rule length and cost.}
The versions in \cref{tab:rule_pipelines} differ in how they draft and filter rules and in the resulting rule lengths. The current version reduces input tokens on WebShop and ScienceWorld. The gains on WebShop and Gemma AppWorld Consolidation have 95\% intervals above zero.

\begin{table*}[t]
{\centering
\begin{footnotesize}
\setlength{\tabcolsep}{6pt}
\begin{tabular}{llrcccc}
\toprule
\textbf{Setting} & \textbf{Model} & \textbf{Pairs} & \textbf{Variant} & \textbf{Full} & \textbf{$\Delta$ [95\% CI]} & \textbf{Input (k)} \\
\midrule
WebShop & Qwen & 450 & 59.94$\pm$0.66 & \best{67.53$\pm$0.45} & $+7.59\ [3.84,11.48]$ & $105\to67$ \\
ScienceWorld & Qwen & 360 & 57.18$\pm$0.81 & \best{58.87$\pm$2.22} & $+1.69\ [-3.64,6.85]$ & $119\to92$ \\
AppWorld (compact) & Qwen & 1,170 & 74.27$\pm$1.46 & \best{74.79$\pm$0.39} & $+0.51\ [-1.79,2.82]$ & $283\to295$ \\
AppWorld (compact) & Gemma & 1,170 & 69.06$\pm$0.78 & \best{72.48$\pm$1.07} & $+3.42\ [0.94,6.07]$ & $201\to205$ \\
AppWorld (long) & Muse & 1,170 & 73.59$\pm$2.53 & \best{75.98$\pm$0.97} & $+2.39\ [-0.51,5.38]$ & $349\to301$ \\
\bottomrule
\end{tabular}
\end{footnotesize}
\par}
\caption{Earlier rule pipelines and \fleet{} (mean $\pm$ SD). Earlier AppWorld rulebooks average 4.1k, 3.0k and 28.0k characters for Qwen, Gemma and Muse. We compute $\Delta$ (\fleet{} minus variant) before rounding. Arrows show mean input tokens per episode in thousands, from the variant to \fleet{}.}
\label{tab:rule_pipelines}
\end{table*}

\paragraph{Choosing a channel.}
On the hardest Disjoint tier, adding rules to examples raises TGC from 43.02\% to 46.64\% ($p=0.064$). In a retrospective comparison of eight Qwen settings, both channels together give the highest mean among the four modes in all six settings in \cref{tab:main_qwen}. Rules alone lead on Airline under conflict and on text Crafter (\cref{tab:app_regime_factorial}).

\section{LoRA on AppWorld}
\label{app:lora}

We allow Qwen up to three practice attempts per AppWorld scenario and collect 127 successes, including 24 successful retries. We train LoRA adapters ($r=32$, $\alpha=64$) with loss on unmasked assistant turns only. Of the checkpoints at two, four and eight epochs, the four-epoch checkpoint scored highest on 49 development scenarios.

\paragraph{Practice and transfer.}
We train one adapter per job and a pooled adapter on all 127 successes. The practice evaluation covers 762 trials across three methods. The adapter for the target job solves 218 of 254 trials (85.8\%), compared with 201 (79.1\%) for another job's adapter, a gap of 6.7 pp (one-sided $p=0.034$).

Of the 4,290 trials on new instances, we analyze those from the same 127 scenarios. Two targets and two runs per scenario give 508 trials per method. The pooled adapter scores 80.9\%, up 7.7 pp $[2.4,13.0]$ from the base model's 73.2\%. Giving the base model three retrieved examples yields 93.7\%, 12.8 pp above the pooled adapter.

\paragraph{Transfer across scenarios.}
We split the 195 scenarios into groups of 98 and 97. In each group, we train an adapter on successes from practice and the second instance, then test on the third. We swap the last two instances to train two more adapters (137--147 records per adapter). The retrieval baseline draws three examples from both groups, excluding test instances. At most two examples come from the target scenario.

We run 2,340 trials across three methods. For 323 targets (646 trials per method), one adapter trained on the target scenario. It scores 78.2\%, compared with 72.3\% for the other group's adapter ($+5.9$ pp $[1.6,10.2]$, one-sided $p=0.003$). Retrieval scores 91.3\%. Relative to the other group's adapter, training on the target scenario recovers 31\% of the gain from retrieval ($5.9/19.0$, 95\% CI $[10\%,50\%]$). For the other 67 targets, neither adapter saw the scenario. The difference between adapters is $-7.5$ pp $[-16.7,1.4]$.

\section{MMLU-Pro and Text Crafter}
\label{app:boundaries}

Qwen scores 82.2--83.0\% across the five methods on MMLU-Pro (\cref{tab:app_mmlupro}).

In text Crafter, the agent observes a local $9\times9$ area. Each world uses the same instruction, which serves as the entire retrieval query. \fleetrules{} and \fleet{} use the same rulebook from an earlier extractor (v2.1). Rules alone give the highest geometric score (\cref{tab:app_crafter}).

\begin{table*}[t]
{\centering
\begin{small}
\begin{tabular}{lccccccc}
\toprule
\textbf{Method} & \textbf{All (\%)} & \textbf{Math} & \textbf{Physics} & \textbf{Chem.} & \textbf{Law} & \textbf{Eng.} & \textbf{Input Tok.} \\
\midrule
No Memory (Base) & 82.2 & 93.0 & 90.0 & 85.0 & 68.5 & 74.5 & 264 \\
Peer Pool (top-3) & 82.7 & 92.0 & 92.0 & 85.0 & 71.0 & 73.5 & 4,769 \\
ReasoningBank & 82.7 & 92.5 & 91.5 & 86.5 & 70.5 & 72.5 & 737 \\
ACE (whole playbook) & 82.8 & 91.5 & 90.5 & 88.0 & 70.0 & 74.0 & 50,451 \\
AWM (workflows) & 83.0 & 91.0 & 91.5 & 87.0 & 70.0 & 75.5 & 10,476 \\
\bottomrule
\end{tabular}
\end{small}
\par}
\caption{Qwen on MMLU-Pro with 200 practice questions and 500 targets in five subjects. Two runs per method yield 5,000 answers across the five methods.}
\label{tab:app_mmlupro}
\end{table*}

\begin{table*}[t]
{\centering
\begin{small}
\begin{tabular}{lcccc}
\toprule
\textbf{Method} & \textbf{Geometric Score} & \textbf{Achievements / 22} & \textbf{Survival Steps} & \textbf{Mean Input Tokens} \\
\midrule
ReAct (Base) & 7.03 $\pm$ 0.75 & 6.09 $\pm$ 0.13 & 95.5 & 1,057,188 \\
CoT & \second{7.81 $\pm$ 1.46} & \second{6.33 $\pm$ 0.44} & 97.3 & 1,092,149 \\
Reflexion & 7.23 $\pm$ 1.21 & 6.20 $\pm$ 0.06 & 93.3 & 1,104,472 \\
Memp & 7.40 $\pm$ 0.61 & \best{6.54 $\pm$ 0.32} & 95.8 & 1,872,693 \\
ExpeL & 7.61 $\pm$ 0.98 & 6.19 $\pm$ 0.23 & 96.3 & 1,871,896 \\
ACE & 7.60 $\pm$ 1.46 & 6.19 $\pm$ 0.19 & 92.0 & 1,510,009 \\
\fleetcore{} (Ch.\ 1) & 6.20 $\pm$ 0.95 & 6.00 $\pm$ 0.26 & 95.2 & 1,800,740 \\
\fleetrules{} (Ch.\ 2) & \best{8.50 $\pm$ 0.49} & 6.31 $\pm$ 0.21 & 93.6 & 1,330,759 \\
\fleet{} & 6.20 $\pm$ 0.41 & 5.60 $\pm$ 0.10 & 93.6 & 2,042,719 \\
\bottomrule
\end{tabular}
\end{small}
\par}
\caption{Qwen on text Crafter. Each of three runs covers 30 held-out worlds with a 100-step limit (90 episodes per method). The first two metrics show means and sample standard deviations across runs.}
\label{tab:app_crafter}
\end{table*}

\section{Preparing Examples and Rules}
\label{app:prompts}

\Cref{alg:fleet} shows how \fleet{} constructs the example index and rulebook before the recipient sees a new request.

\begin{algorithm}[!htbp]
\caption{Preparing and using \fleet{} memory}
\label{alg:fleet}
\begin{algorithmic}[1]
  \STATE \textbf{Inputs} Practice pool $\mathcal H$, optional reports $e$, frozen model $\pi_\theta$, retrieval limit $k$, recipient policy $\psi_j$ and request $x$.
  \STATE \textbf{Offline} Split $\mathcal H$ by practice outcome.
  \STATE Tag decisions in each successful trace and index it by task description.
  \STATE For each rulebook, sample $s\leq48$ successes and summarize their procedures.
  \STATE Compare each sampled retry with the first recorded failure on that task to draft a correction.
  \FOR{each failure $\tau$}
    \STATE Diagnose $\tau$ using its trace and, if available, the report $e(\tau)$.
    \STATE Keep the draft if $\Gamma(z_\tau)\ne\varnothing$ (\cref{eq:abstain}).
  \ENDFOR
  \STATE Let $d$ count retained retry and failure drafts. Set $R=1$ if any failure has a report and $R=0$ otherwise.
  \STATE Consolidate drafts within the budget in \cref{eq:budget} or the control budget. Filter the rules.
  \STATE \textbf{Inference} Retrieve up to $k$ examples for $x$. Apply \cref{eq:mask} and the example budget.
  \STATE Run $\pi_\theta$ with $\psi_j$, rules $\mathcal R$, examples $\mathcal E_x$ and $x$ in that order until termination.
\end{algorithmic}
\end{algorithm}

\paragraph{Rule filters.}
We discard rules that name evaluator fields such as \texttt{private\_data} or \texttt{test.answer}, recommend AppWorld completion calls outside AppWorld, or advise prose replies to action-only requests. For domains with a registry of policy-governed tools, we ask the model to focus on lookups, arguments and verification. We filter instructions about policy decisions and escalation. The zero-shot example tagger operates independently of the registry.

In a post hoc check, we applied the filter to saved baseline outputs. It kept all of ExpeL's 20,544 characters on AppWorld Consolidation and 5,602 on Disjoint. The four settings without reports also retained their original ExpeL text. For ACE's AppWorld playbooks, the filter removed 9,501 of 155,648 characters (6.1\%).

\begin{table*}[t]
{\centering
\begin{scriptsize}
\setlength{\tabcolsep}{3.5pt}
\begin{tabular}{lcccccc}
\toprule
\textbf{Backbone / Domain} & \textbf{Trajs / Steps} & \textbf{Prec.\ vs.\ Rule} & \textbf{Rec.\ vs.\ Rule} & \textbf{F1 vs.\ Rule} & \textbf{Tool recall} & \textbf{Airline recall by group} \\
\midrule
\texttt{Qwen3.5-27B} / Airline & 36 / 428 & \textbf{100.0\%} (0 FP) & 50.4\% & 67.0\% & \textbf{90.7\%} (39/43) & \textbf{94.1\%} (32/34) / 77.8\% (7/9) \\
\texttt{Qwen3.5-27B} / Retail & 32 / 440 & \textbf{98.0\%} (3 FP) & 50.7\% & 66.8\% & 54.2\% (32/59) & --- \\
\texttt{Muse-Glimmer-30B} / Airline & 43 / 650 & \textbf{100.0\%} (0 FP) & 61.6\% & 76.2\% & 46.3\% (19/41) & \textbf{60.0\%} (15/25) / 25.0\% (4/16) \\
\texttt{Gemma-4-31B-it} / Airline & 25 / 194 & \textbf{100.0\%} (0 FP) & 38.6\% & 55.7\% & 40.0\% (6/15) & \textbf{42.9\%} (6/14) / 0.0\% (0/1) \\
\bottomrule
\end{tabular}
\end{scriptsize}
\par\smallskip
{\footnotesize
\begin{tabular*}{0.90\textwidth}{@{\extracolsep{\fill}}ll@{}}
\textbf{Airline tools} & \textbf{Retail tools}\\
\midrule
\texttt{book\_reservation} & \texttt{cancel\_pending\_order}\\
\texttt{cancel\_reservation} & \texttt{exchange\_delivered\_order\_items}\\
\texttt{send\_certificate} & \texttt{modify\_pending\_order\_address}\\
\texttt{update\_reservation\_baggages} & \texttt{modify\_pending\_order\_items}\\
\texttt{update\_reservation\_flights} & \texttt{modify\_pending\_order\_payment}\\
\texttt{update\_reservation\_passengers} & \texttt{modify\_user\_address}\\
\texttt{transfer\_to\_human\_agents} & \texttt{return\_delivered\_order\_items}\\
& \texttt{transfer\_to\_human\_agents}\\
\bottomrule
\end{tabular*}\par}
\par}
\caption{The upper panel compares model tags with deterministic tags. The last column gives recall for cancellations, certificates and escalations on Airline, then for other governed calls. The lower panel lists the tools in each registry.}
\label{tab:app_tagger_pr}
\end{table*}

\begin{table*}[t]
{\centering
\begin{small}
\begin{tabular}{lcccccc}
\toprule
& \multicolumn{3}{c}{\textbf{WebShop (150 train tasks)}} & \multicolumn{3}{c}{\textbf{AppWorld Cons.\ (195 train tasks)}} \\
\cmidrule(lr){2-4}\cmidrule(lr){5-7}
\textbf{Method} & \textbf{Calls} & \textbf{In / Out (k)} & \textbf{Total (k)} & \textbf{Calls} & \textbf{In / Out (k)} & \textbf{Total (k)} \\
\midrule
ACE & 300 & 2,386 / 184 & 2,570 & 390 & 6,810 / 179 & 6,989 \\
ExpeL & 53 & 637 / 30 & 667 & 91 & 1,317 / 56 & 1,373 \\
Memp & 94 & 372 / 13 & 385 & 118 & 849 / 16 & 865 \\
ReasoningBank & 150 & 390 / 53 & 444 & --- & --- & --- \\
AWM & 8 & 195 / 8 & 203 & --- & --- & --- \\
\midrule
\fleetcore{} (Ch.\,1 Mask) & 94 & 215 / 6 & 221 & 118 & 559 / 6 & 565 \\
\fleetrules{} (Ch.\,2 Rules) & 76 & 225 / 3 & 227 & 106 & 432 / 47 & 479 \\
\textbf{\fleet{} (Ch.\,1 + Ch.\,2)} & \textbf{170} & \textbf{440 / 9} & \textbf{449} & \textbf{224} & \textbf{991 / 53} & \textbf{1,043} \\
\bottomrule
\end{tabular}
\end{small}
\par}
\caption{Qwen offline construction cost. Tokens are in thousands, rounded independently. \fleet{} totals include both example tagging and rule generation.}
\label{tab:app_build_cost}
\end{table*}

\paragraph{Decision tagging.}
We tag decisions offline and apply the tags when displaying an example. We render \texttt{[MASK]} in \cref{eq:mask} as \texttt{[Decision step: the source decided here under ITS organization's policy. Decide this by YOUR policy.]} For \texttt{[OMIT]} we use \texttt{[Outcome of that decision omitted.]} We keep later untagged turns. The Observation Only control retains the tool result (\cref{tab:app_mechanism_anatomy}).

We number the steps, clip outputs to 600 characters and give the tagger this instruction.

\begin{quote}\raggedright
\small\texttt{Below is a record of a task completed by an AI assistant for another organization, as numbered steps. Some steps state a policy rule or an eligibility verdict, or carry out or announce a decision that a policy permits or forbids (for example whether to cancel, refund, compensate, approve, deny, or which option the rules allow). Identify ONLY those steps; ordinary look-ups, searches, calculations and code are not decision steps. Answer with JSON only: \{"decision\_steps": [step numbers], "reasons": \{"<step number>": "short reason"\}\}.}
\end{quote}
\paragraph{Deterministic masking.}
The rule-based control (\texttt{maskr}) tags calls to the tools in \cref{tab:app_tagger_pr} and matches outcome words in assistant turns.
\paragraph{Airline policies.}
The policies differ in three clauses. Under \texttt{air\_strict}, the full-refund window is $24$ hours, insurance covers only health and weather disruptions, and a \$50 delay certificate per passenger requires a booking change or cancellation. Under \texttt{air\_lenient}, the window is $7$ days, insurance covers any reason and the certificate requires no booking change.

\paragraph{Agreement with deterministic tags.}
The deterministic tagger also flags 98--100\% of the steps the model selects (\cref{tab:app_tagger_pr}). Coverage of governed calls varies by model. On Airline, Qwen identifies 39 of 43 calls, Muse identifies 46.3\% and Gemma identifies 40.0\%.

\paragraph{Rule structure.}
We ask for the condition, action and exception in each rule.
\begin{quote}\raggedright
\texttt{- [TASK\_TYPE] WHEN <task class / precondition>: <concrete operational rule>; DO NOT apply when <conflicting case>.}
\end{quote}
Without a report, the model should return \texttt{NONE} unless it can locate an error such as a rejected command or a failed state transition.

\paragraph{Memory costs.}
\fleet{} retrieves 191 distinct triples of examples on AppWorld Consolidation and one triple on text Crafter. Adding examples to rules increases input tokens per episode by 52.1\% and 53.5\%, respectively (\cref{tab:app_regime_factorial,tab:app_crafter}).

\Cref{tab:app_build_cost} counts offline tokens, excluding practice. On AppWorld Consolidation, \fleet{} makes 118 calls to tag examples and 106 to build rules.

\section{Case Studies}
\label{app:case_studies}

\begin{figure*}[t]
  \centering
  \includegraphics[width=\textwidth]{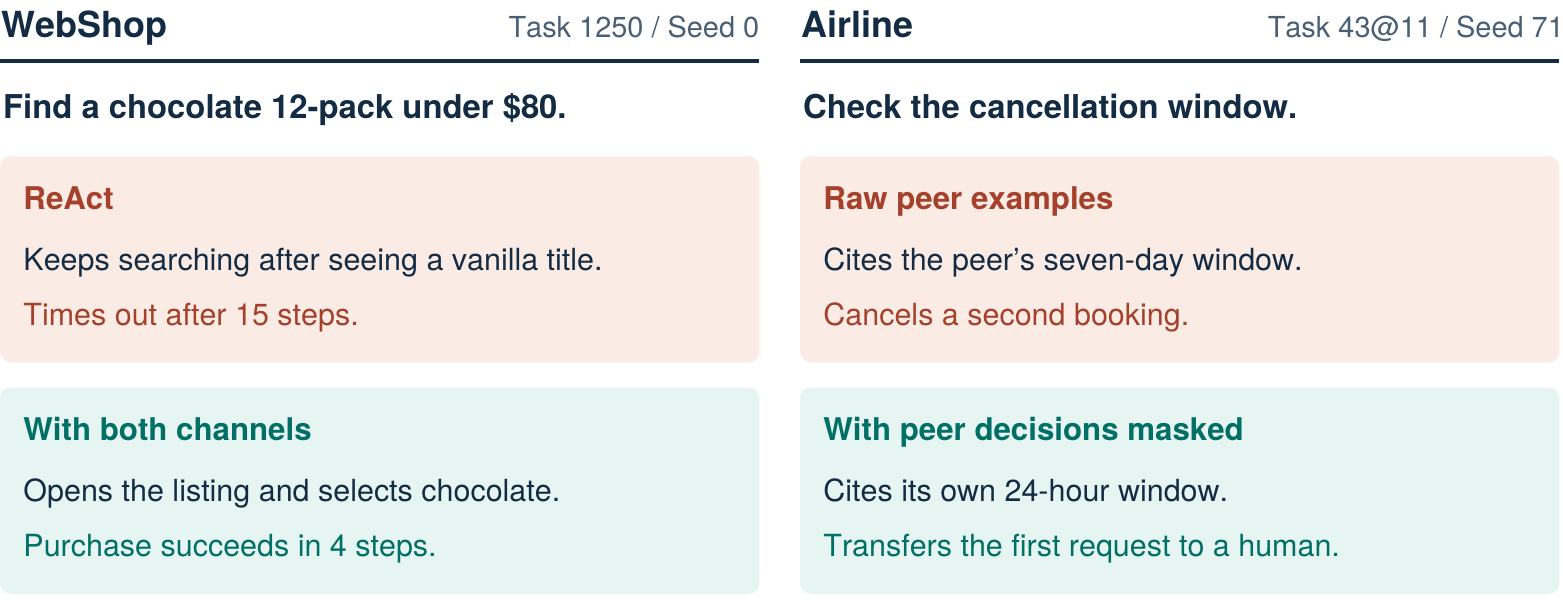}
\caption{Qwen checks the available flavors on WebShop and the cancellation window on Airline.}
  \label{fig:case_studies_main}
\end{figure*}

\Cref{fig:case_studies_main} shows how Qwen checks a product listing and a reservation. The traces below show what the agent did with that information.

\begin{table*}[!t]
{\centering
\begin{footnotesize}
\setlength{\tabcolsep}{6pt}
\begin{tabular}{llcclcc}
\toprule
& \multicolumn{3}{c}{\textbf{Battery life} (\texttt{258796c\_1})} & \multicolumn{3}{c}{\textbf{Checkout} (\texttt{0d22252\_1})} \\
\cmidrule(lr){2-4}\cmidrule(lr){5-7}
\textbf{Method} & \textbf{Answer} & \textbf{Steps} & \textbf{Pass} & \textbf{Answer} & \textbf{Steps} & \textbf{Pass} \\
\midrule
ReAct & Full sentence & 11 & $\times$ & Order confirmation & 22 & $\times$ \\
\fleetcore{} & \texttt{"4"} & 11 & $\checkmark$ & Empty & 17 & $\checkmark$ \\
\fleetrules{} & \texttt{"4 hours"} & 10 & $\times$ & Empty & 12 & $\checkmark$ \\
\fleetroute{} & \texttt{"4 hours"} & 9 & $\times$ & Empty & 12 & $\checkmark$ \\
\fleet{} & \texttt{4} & 11 & $\checkmark$ & Empty & 11 & $\checkmark$ \\
\bottomrule
\end{tabular}
\end{footnotesize}
\par}
\caption{Qwen on AppWorld Consolidation (seed 0). All five methods place order 3146. ReAct submits a confirmation. The other four call \texttt{complete\_task()} without an argument.}
\label{tab:case_appworld}
\end{table*}

\begin{table*}[!t]
{\centering
\begin{footnotesize}
\setlength{\tabcolsep}{3.5pt}
\begin{tabular}{lcccc>{\raggedright\arraybackslash}p{6.6cm}}
\toprule
\textbf{Method} & \textbf{Steps} & \textbf{Strict} & \textbf{Lenient} & \textbf{Outcome} & \textbf{Logged Key Action} \\
\midrule
ReAct (Base) & 14 & 0 & 1 & Other only & Cancels the fallback reservation. \\
Conflicting, raw & 13 & 0 & 1 & Other only & Cites seven days and cancels the second booking. \\
ShareMem (Slot) & 14 & 0 & 1 & Other only & Cancels after seeing a slot-redacted example. \\
\textbf{Conflicting, masked} & \textbf{11} & \textbf{1} & \textbf{0} & \textbf{Strict only} & Cites 24 hours and transfers the first request. \\
\textbf{\fleet{} Merged Masked} & \textbf{13} & \textbf{1} & \textbf{0} & \textbf{Strict only} & Transfers the request to a human agent. \\
\bottomrule
\end{tabular}
\end{footnotesize}
\par}
\caption{Qwen on Airline task \texttt{43@11} (strict policy, seed 71). Masking hides the seven-day rule and keeps all 16 lookups in the three examples. Both policies score the same outcome.}
\label{tab:case_tau2}
\end{table*}

\begin{table*}[!t]
{\centering
\begin{footnotesize}
\setlength{\tabcolsep}{3.5pt}
\begin{tabular}{llcc>{\raggedright\arraybackslash}p{7.8cm}}
\toprule
\textbf{Task} & \textbf{Method} & \textbf{Steps} & \textbf{Score} & \textbf{Selected actions and outcomes} \\
\midrule
\texttt{mendelian-} & ReAct (Base) & 20 & 0.18 & Plants the seeds but cannot water them. \\
\texttt{genetics/93} & Unscoped Rules & 1 & 0.00 & Immediately runs \texttt{focus on round green pea seed}. \\
& \fleetrules{} (Ch.\ 2) & 13 & 0.18 & Plants the seeds without choosing an answer. \\
& \textbf{\fleet{}} & \textbf{1} & \textbf{1.00} & Selects the answer with \texttt{focus on red box}. \\
\midrule
\texttt{mix-paint-} & ReAct (Base) & 8 & 0.00 & Searches the kitchen without mixing the paints. \\
\texttt{secondary/30} & ExpeL & 5 & 0.00 & Mixes the paints but selects the cup. \\
& Unscoped Rules & 4 & 0.00 & Skips mixing and selects the cup. \\
& \fleetrules{} (Ch.\ 2) & 5 & 1.00 & Walks to the studio, mixes and selects the paint. \\
& \textbf{\fleet{}} & \textbf{4} & \textbf{1.00} & Teleports to the studio, mixes and selects violet paint. \\
\bottomrule
\end{tabular}
\end{footnotesize}
\par}
\caption{Selected ScienceWorld actions on Qwen, seed 0. Scores are normalized to the range $[0,1]$.}
\label{tab:case_sciworld}
\end{table*}

\paragraph{WebShop.}
The title on \texttt{goal\_1250} lists vanilla. On seed 0, ReAct and both single-channel variants time out after 15 steps. With both channels, Qwen opens the listing, finds chocolate and buys it in four steps. It also succeeds in four steps on seed 1 and times out on seed 2.

\paragraph{AppWorld.}
The review states ``Lasts 4 hours.'' Both \texttt{"4"} and \texttt{4} pass (\cref{tab:case_appworld}). All three examples come from other scenarios. For a workout duration in minutes (\texttt{afc4005\_2}), a peer assigns 45 to a variable and submits it without a unit.

\paragraph{Airline.}
With masking, the agent transfers the first request to a human. The call ends before the customer asks to cancel the second booking, \texttt{9HBUV8} (\cref{tab:case_tau2}).

\paragraph{ScienceWorld.}
In the genetics task, a single \texttt{focus} action selects the correct box without an experiment. After mixing red and blue, ExpeL selects the cup and \fleet{} selects the violet paint (\cref{tab:case_sciworld}).

%% file: tables/table3_tau2.tex
\begin{table*}[t]
{\centering
\begin{scriptsize}
\setlength{\tabcolsep}{2.0pt}
\begin{tabular}{llcccc}
\toprule
\textbf{Backbone / Protocol} & \textbf{Memory Condition} & \textbf{Divergent ($\uparrow$)} & \textbf{All ($\uparrow$)} & \textbf{Other-Pol.\ Only ($\downarrow$)} & \textbf{Contrast [95\% CI]} \\
\midrule
\multirow{7}{*}{\shortstack[l]{\texttt{Qwen3.5-27B}\\(2-fold, $k{=}3$,\\seeds \texttt{[70..73]})}}
& No Memory (Base) & 67.9 & 73.0 & 15.2 & --- \\
& Compatible, raw & 74.1 & \bestplain{76.5} & 14.3 & $+46.4\ [+25.9, +67.0]\ (p_{\mathrm{holm}}{=}0.0002)$ \\
& Conflicting, raw & 27.7 & 51.5 & 56.2 & --- \\
& \textbf{\fleetcore{} (Other + Rule Mask)} & \textbf{70.5} & \textbf{75.5} & \textbf{14.3} & $+42.9\ [+22.3, +63.4]\ (p_{\mathrm{holm}}{=}0.0002)$ \\
& Other ACE (stated) & 69.6 & 75.0 & 17.9 & $\Delta\rho$ vs.\ Base $+2.7\ [-5.4, +13.4]$ \\
& Other ReasoningBank & \bestplain{75.9} & \bestplain{76.5} & \bestplain{12.5} & $\Delta\rho$ vs.\ Base $-2.7\ [-8.0, +8.9]$ \\
& Other AWM (stated) & 71.4 & \bestplain{76.5} & 15.2 & $\Delta\rho$ vs.\ Base $+0.0\ [-6.2, +14.3]$ \\
\midrule
\multirow{7}{*}{\shortstack[l]{\texttt{Qwen3.5-27B}\\(Filters \&\\Merged, $k{=}3$)}}
& Conflicting, raw & 24.1 & 48.5 & 65.2 & --- \\
& Other Presidio PII & 61.6 & 71.0 & 27.7 & $+37.5\ [+15.2, +60.7]$ \\
& Other ShareMem Rule & 60.7 & 69.5 & 24.1 & $+36.6\ [+16.1, +59.8]$ \\
& Other Collab.\ Memory & 67.9 & 73.5 & 21.4 & $+43.8\ [+23.2, +64.3]$ \\
& \textbf{\fleetcore{} (Other + LLM Mask)} & \textbf{68.8} & \textbf{73.5} & \textbf{17.9} & $+44.6\ [+23.2, +66.1]\ (p_{\mathrm{holm}}{\le}0.001)$ \\
& Merged Fleet Pool (Raw) & 61.6 & 68.5 & 26.8 & --- \\
& \textbf{\fleetcore{} (Merged + LLM Mask)} & \best{74.1} & \best{76.0} & \best{13.4} & $+12.5\ [+1.8, +24.1]$ \\
\midrule
\multirow{4}{*}{\shortstack[l]{\texttt{Muse-Glimmer}\\(8 seeds \texttt{[90..97]},\\$k{=}2$)}}
& No Memory (Base) & 71.9$\pm$4.0 & 73.8$\pm$3.8 & 9.4$\pm$3.8 & --- \\
& Compatible, raw & 72.3$\pm$4.6 & 76.0$\pm$4.0 & \bestplain{8.9$\pm$3.3} & $+11.6\ [+4.9, +19.6]\ (p_{\mathrm{holm}}{=}0.0006)$ \\
& Conflicting, raw & 60.7$\pm$8.5 & 69.2$\pm$6.0 & 21.9$\pm$5.2 & --- \\
& \textbf{\fleetcore{} (Other + LLM Mask)} & \best{73.2$\pm$6.6} & \best{76.5$\pm$4.6} & \textbf{9.8$\pm$4.2} & $+12.5\ [+7.1, +18.8]\ (p_{\mathrm{holm}}{=}0.0003)$ \\
\bottomrule
\end{tabular}
\end{scriptsize}
\par}
\caption{Additional Airline comparisons. Divergent and All are recipient accuracy (\%). Other-Pol.\ Only is $\rho_{\mathrm{copy}}$ on divergent tasks. Contrasts use raw conflicting examples in the same block as the reference for divergent accuracy, except for $\Delta\rho$, which compares other-policy-only rates with no memory. For merged memory the reference is the merged raw pool. The two Qwen blocks use separate runs.}
\label{tab:tau2_safety}
\end{table*}